\pdfoutput=1
\documentclass{article} %
\usepackage{iclr2027_conference,times}

\usepackage{amsmath,amsfonts,bm}

\def\eqref#1{equation~\ref{#1}}

\def\1{\bm{1}}

\DeclareMathAlphabet{\mathsfit}{\encodingdefault}{\sfdefault}{m}{sl}
\SetMathAlphabet{\mathsfit}{bold}{\encodingdefault}{\sfdefault}{bx}{n}

\usepackage{hyperref}
\usepackage{fontawesome5}
\usepackage{url}
\usepackage{booktabs}
\usepackage{tabularx} %
\usepackage{multirow}
\usepackage{graphicx}
\usepackage{roboto}   %
\usepackage{tikz}
\usetikzlibrary{arrows.meta,calc,positioning,decorations.pathreplacing,decorations.markings,shapes.geometric}
\usepackage{pgfplots} %
\pgfplotsset{compat=1.18}
\usepackage{pifont}
\usepackage{placeins} %
\usepackage{capt-of}  %

\title{Learning a Spatial Memory Codec for Video World Models}

\author{\normalfont
\begin{tabular}{@{}c@{}}
\rev{\textbf{Maksym Aslianskyi}\textsuperscript{1}\quad
\textbf{Kfir Aberman}\textsuperscript{2}\quad
\textbf{Chaim Baskin}\textsuperscript{3}\quad
\textbf{Or Patashnik}\textsuperscript{1}}\\[4pt]
\rev{\textsuperscript{1}Tel Aviv University\qquad \textsuperscript{2}Google DeepMind\qquad
\textsuperscript{3}INSIGHT Lab, Ben-Gurion University of the Negev}\\[4pt]
{\hypersetup{pdfborder={0 0 0}}\href{https://aslyansky-m.github.io/spatial-memory-codec/}{\textcolor{projectlink}{\faGlobe\ Project Page}}}
\end{tabular}
}

\usepackage[table]{xcolor}
\definecolor{projectlink}{RGB}{52,110,160}
\definecolor{expblue}{HTML}{2929E6}
\definecolor{g2}{HTML}{6B6B6B}

\newcommand{\rev}[1]{#1}

\newcommand{\crrev}[1]{#1} %

\usepackage{amsthm}
\newtheorem{proposition}{Proposition}

\iclrfinalcopy %
\begin{document}

\maketitle

\vspace{-10pt}
\begingroup
\centering
\resizebox{0.78\linewidth}{!}{\input{figures/teaser.tikz}}
\vspace{-6pt}
\captionof{figure}{Video world models must remember a place after its earlier views leave recent context \textbf{(A)}; otherwise, the scene can change on return \textbf{(B)}.
Keeping the full history in context is costly.
Our learned codec compresses past video into addressable entries and searches compact landmarks by target pose and time \textbf{(C)}, supplying relevant evidence within a fixed read budget.}
\label{fig:teaser}
\endgroup
\vspace{6pt}

\begin{abstract}
\vspace{-6pt}
Generative video world models are emerging as a foundation for interactive agents, simulators, and creative tools that synthesize visual trajectories through spatial environments. 
Scaling such models to long trajectories requires more than local temporal coherence: when a place is revisited, the model must recover visual information from much earlier observations.
Since keeping all observations in the model's context is not scalable, the model needs a long-term memory that preserves useful visual information while keeping storage compact and retrieval efficient.
Existing approaches summarize history into a fixed-size state, retain a growing archive, or rely on explicit 3D reconstruction.
These choices can lose important visual information, incur high storage and retrieval costs, or require hand-crafted update rules.
We introduce a learned spatial memory codec that stores history in compact learned entries.
These entries are retrieved by a reader through a hierarchical, pose-indexed mechanism that efficiently selects those most relevant to each generated view.
Specifically, each video chunk is compressed into a small set of entries, each paired with a compact index representation that we call a landmark.
Each landmark summarizes its corresponding entry and records where and when it was observed. 
To form the generation context, the reader first selects a fixed-size set of the most relevant landmarks and then uses only their corresponding entries.
We show that our memory codec balances compact storage, efficient retrieval, and consistent generation across challenging revisits, including viewpoint changes and full U-turns.
We further demonstrate retrieval from nearly two hours of observations, far beyond the training horizon.

\end{abstract}

\section{Introduction}
\label{sec:intro}

Recent advances in video models have motivated their use for generating interactive trajectories through visual environments~\citep{genie3,matrixgame35}.
Such trajectories require long-term memory: when a place is revisited, the model should remain consistent with what it showed before.
In video diffusion transformers, such consistency is typically achieved by attention over the frame context~\citep{wan}.
However, extending this context to all past observations is not practical, because attention cost grows quadratically with context length~\citep{vaswani2017attention}.
This creates the need for a memory mechanism that stores historical visual information outside the generator context and retrieves only what is needed.

A memory module must balance storage, retrieval cost, and consistency.
These goals are coupled in several ways.
Compressing history reduces storage, but can remove details needed at revisits.
A larger archive preserves more information, but increases retrieval cost.
Reading a small archive subset is efficient, but effective only if it contains the information needed for the target view.

One way to ease the storage--retrieval tradeoff is to make memory addressable, giving each stored item a lightweight index used to identify relevant content before it is read.
Explicit 3D memories are naturally indexed by spatial location but rely on reconstruction pipelines and hand-designed update rules~\citep{gen3c,vmem}.
Hybrid memories combine explicit geometric retrieval with learned conditioning but retain predefined spatial representations and retrieval rules~\citep{mosaicmem,matrixgame35}.
Fully learned memories avoid explicit reconstruction, but fixed-size states may discard information needed for revisits, whereas growing compressed histories make retrieval increasingly costly~\citep{gimworld,car,relic}.

We introduce a method that treats long-term memory as a learned codec for world state: an encoder writes compact representations of past observations, and a reader decodes the subset needed by the video generator.
Each observed video chunk is compressed into learned memory entries, reducing the storage required for a growing archive.
To allocate storage adaptively, an importance ordering determines how much storage each chunk receives according to \crrev{a maximum allowed drop in reconstruction quality}.
For efficient retrieval, each entry is paired with a compact index representation, called a landmark, that serves as its address.
At query time, given the pose and time of a target view, the reader scores the landmarks to select relevant entries and decodes only those entries into target-view features, forming a hierarchical retrieval mechanism we call Sparse Landmark Attention.
Together, compact entries, adaptive storage, and learned landmark retrieval provide a practical balance between storage, retrieval cost, and consistency.

We train the method in two stages.
First, we train the memory codec and landmark-based reader through future-view reconstruction.
Second, we jointly train the codec and video generator end to end, using retrieved memory features as context.
At inference, the memory uses either a fixed archive of observed context or an autoregressively updated archive of generated chunks.

We first evaluate the memory codec independently of the video generator through held-out-view reconstruction, examining compression, sparse retrieval, adaptive storage, and long-context behavior.
We then integrate the memory with the video generator, and compare against existing world models.
Across these experiments, we consider dynamic environments, revisits from nearby viewpoints, reverse traversals and U-turns, and archives spanning nearly two hours.

Our contributions are threefold:
\vspace{0pt}
\begingroup
\setlength{\leftmargini}{1.2em}
\setlength{\topsep}{0pt}
\setlength{\partopsep}{0pt}
\begin{itemize}
\setlength{\itemsep}{0pt}
\setlength{\parsep}{0pt}
\item \textbf{A learned spatial memory architecture.}
We store history in compact, adaptively allocated entries, each paired with a learned landmark address for pose-conditioned hierarchical retrieval under a bounded read budget.
\item \textbf{A training framework for generation-aware memory.}
Our two-stage training strategy combines future-view reconstruction pretraining with joint optimization of the memory codec and video generator, enabling memory representations that specialize in video generation.
\item \textbf{An empirical demonstration of scalable, consistent video generation.}
Across \rev{178} clips from \rev{seven} datasets, our bidirectional video model improves mean PSNR by 1.83\,dB, reduces LPIPS by 28\%, and reduces camera rotation error by 47\% relative to the strongest baseline on each metric. The memory also scales to nearly two-hour archives without long-context fine-tuning.
\end{itemize}
\endgroup
\vspace{8pt}

\section{Related Work}
\vspace{-6pt}
\label{sec:related}

\paragraph{Explicit and hybrid spatial caches.}
World models and camera-controlled video generators index observations using reconstructed point clouds or surfels~\citep{gen3c,vmem}, pose- and time-indexed frames~\citep{worldmem}, or 3D-localized patches~\citep{mosaicmem}.
Hybrid world models combine camera-aware memory with autoregressive temporal context~\citep{matrixgame30,matrixgame35,alayaworld}.
These memories offer interpretable spatial access through explicit geometry or pose-based retrieval.
We instead learn the stored entries and their retrieval without maintaining a persistent 3D map.

\vspace{-11pt}
\paragraph{Implicit and cache-native memory.}
Long-context models carry compressed, recurrent, or test-time learned states~\citep{compressive,rmt,titans}.
Video world models compress history into fixed-size states~\citep{gimworld}, retrieve historical frames or cached features into a bounded context~\citep{worldplay,reworld}, or maintain compressed histories accessed through attention or pruning~\citep{relic,car,worldkv,worldtrace}.
Learned retrieval methods query the full context in shallow layers~\citep{memlearner} or select full-resolution KV chunks using pooled query-key summaries~\citep{wonder}.
Related long-video methods use sparse selection or distant-history reconstruction~\citep{moc,ringforcing}.
We instead learn compact entries and dedicated pose- and time-aware landmarks for hierarchical retrieval under a bounded read budget.

\vspace{-11pt}
\paragraph{Learned and variable-rate codecs.}
Building on nested dropout~\citep{nesteddropout}, flexible visual tokenizers learn ordered, variable-length codes using nested or tail-token dropout~\citep{elastictok,flextok,adaptok}.
However, they target visual reconstruction and generation rather than persistent memory for world models.
Existing world models instead use fixed-rate codecs~\citep{mira} or allocate compression using predefined relevance rules~\citep{worldpack}.
We apply learned variable-rate representation to long-term world-model memory, using nested dropout and learned allocation to adapt storage per observed video chunk.

\vspace{-11pt}
\paragraph{Novel-view synthesis and geometry-aware state.}
Feed-forward geometry models such as VGGT and VGGT-$\Omega$ learn cross-view features for 3D reconstruction~\citep{vggt,vggtomega}.
Learned novel-view synthesis methods adapt such encoders or directly compress fixed source views into latent scene representations queried to render targets~\citep{lagernvs,srt,lvsm}.
They primarily reconstruct supplied scenes rather than maintain memory over growing trajectories or generate newly explored content.
Related video world models use geometry-aware state to coordinate views or retrieve pose-aligned tokens~\citep{multiworld,captainsafari}.
\rev{CineScene conditions a video generator on VAE tokens and VGGT features of a fixed set of scene images, without explicit 3D reconstruction~\citep{cinescene}.}
Our method instead writes learned entries to a persistent archive for continued generation.

\vspace{-11pt}
\paragraph{Sparse access.}
Sparse attention reduces computation by restricting expensive token-level attention to a selected subset of tokens or blocks.
HiLS, building on Landmark Attention, applies this hierarchy to long-context language models by using compact landmarks to select relevant token blocks before accessing their full tokens~\citep{landmarkattn,hils}.
We adapt this mechanism to spatial memory for video world models by replacing text blocks with learned memory entries and selecting them using the target pose and time.
Each entry has a learned landmark, and PRoPE~\citep{prope} encodes relative camera geometry during selection.

% !TEX root = ../iclr2027_conference.tex
\vspace{-6pt}
\section{Method}
\label{sec:method}
\vspace{-6pt}

\begin{figure}[!t]
\centering
\resizebox{\linewidth}{!}{\input{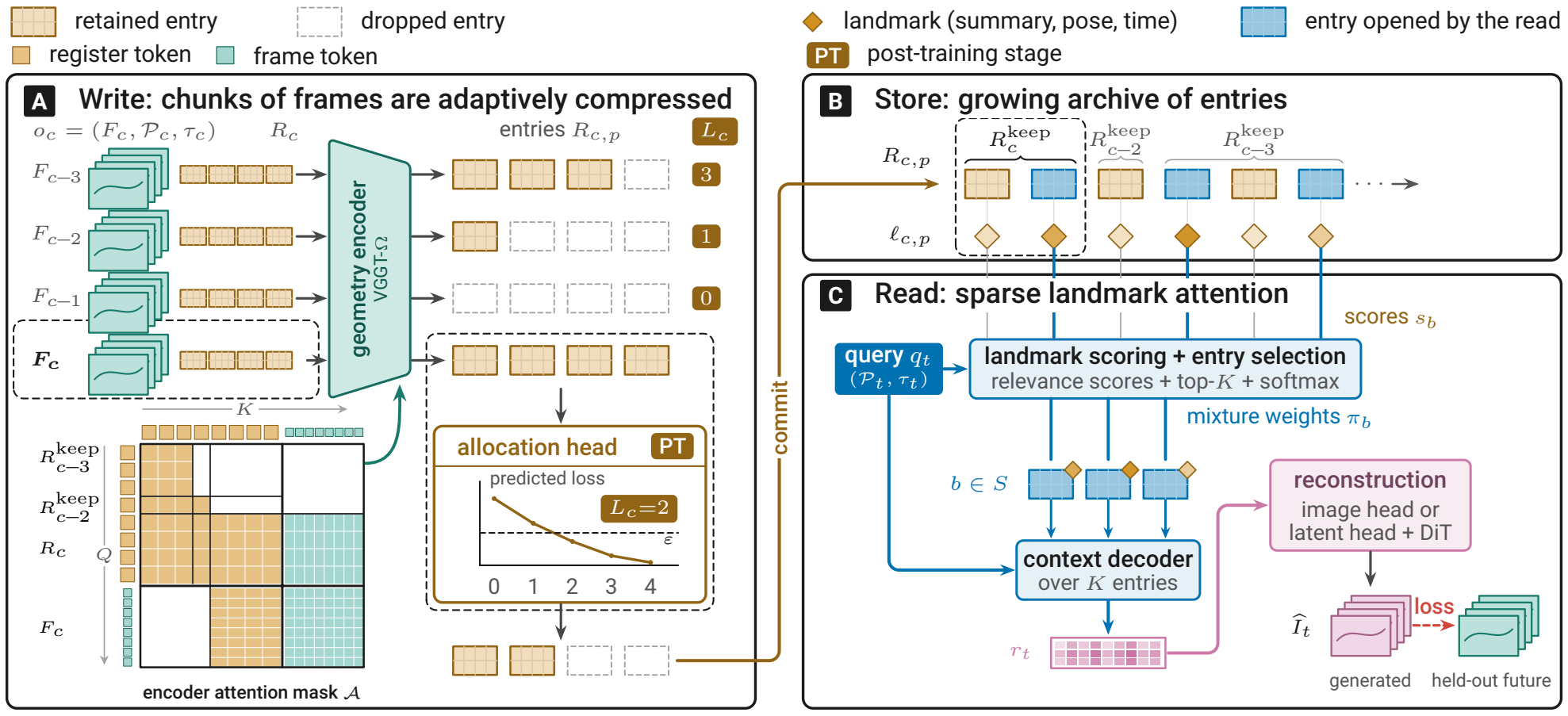}}
\vspace{-20pt}
\caption{
\textbf{Overview of our learned spatial memory codec.}
\textbf{(A) Write:} the writer compresses each observed video chunk into an adaptively allocated set of memory entries.
\textbf{(B) Store:} retained entries are committed to a growing archive, and each entry is paired with a compact landmark.
\textbf{(C) Read:} given a target pose and time, the reader scores the landmarks, selects the top-$K$ entries, and decodes only the selected entries into target-view features.
}
\vspace{-10pt}
\label{fig:method}
\end{figure}

We formulate long-term memory as a learned spatial codec: it encodes past video observations into a compact representation and decodes the visual information needed for a new view on demand.
The codec supports two operations on an \textit{archive} of learned memory entries: \textit{writing} and \textit{reading}.
The writer encodes each observed video chunk into a small set of learned memory entries (Figure~\ref{fig:method}A).
When a memory entry is committed to the archive, it is paired with a compact landmark that summarizes the entry and serves as its retrieval address (Figure~\ref{fig:method}B).
Given the pose and time of a target view requested by a downstream module (e.g., a video generator), the reader scores the landmarks, selects the $K$ most relevant entries, and decodes them into target-view features (Figure~\ref{fig:method}C).

\vspace{-4pt}
\subsection{Writing Learned Memory Entries}
\vspace{-4pt}
\label{sec:method:encoder}

At write step $c$, the writer (illustrated in Figure~\ref{fig:method}A) receives an eight-frame observation chunk $o_c=(F_c,\mathcal P_c,\tau_c)$, where $F_c$, $\mathcal P_c$, and $\tau_c$ denote visual frames, camera poses, and observation times, respectively.
Its geometry encoder, initialized from VGGT-$\Omega$~\citep{vggtomega}, jointly processes $o_c$ and $L_{\max}$ learned register token sets (orange grids). \rev{In early experiments, a writer that encoded Wan VAE latents reached only 15.6--16.1\,dB validation PSNR, compared with 18.4\,dB for VGGT-$\Omega$ features under the same setting, which motivated this choice.} The encoder also attends to key-value representations cached from the preceding $W$ observation chunks.
The encoder discards its frame outputs and uses the register outputs as candidate memory entries $R_c=(R_{c,0},\ldots,R_{c,L_{\max}-1})$, where each $R_{c,p}\in\mathbb R^{hw\times D}$ is an $h\times w$ grid of $D$-dimensional tokens.
A post-trained allocation head predicts a content-dependent number $L_c$ of entries to retain and commits the corresponding prefix $R_c^{\mathrm{keep}}=(R_{c,0},\ldots,R_{c,L_c-1})$ to the archive.

\vspace{-8pt}
\paragraph{Geometry-aware causal encoding.}
To encode spatially meaningful memory entries, we associate each frame's tokens with its camera pose and observation time.
The register token sets have no observed pose or time of their own, so each is assigned to that of a distinct predefined frame in the chunk.
To preserve camera relationships under changes to the global coordinate frame, $\pi^3$-style~\citep{pi3x} pose-injection blocks in the encoder use PRoPE~\citep{prope} to encode \emph{relative} camera geometry and temporal RoPE~\citep{rope} to encode observation time. Table~\ref{tab:implementation-config} lists the camera assignments of the register token sets.

To account for repeated observations, the encoder attends to a KV cache of retained entries from recent chunks when encoding a new one.
Specifically, it operates over a local window of $W+1$ chunks with causal attention that prevents access to future chunks.
Figure~\ref{fig:method}A illustrates the attention mask, with queries along the rows and keys along the columns, and Equation~\ref{eq:mixer-mask} defines it.

\vspace{-8pt}
\paragraph{Adaptive retention.}
\label{sec:method:write}
A fixed allocation wastes storage on redundant chunks that need fewer entries.
To reduce this waste, we apply nested dropout~\citep{nesteddropout} during codec pretraining: the decoder receives only a prefix $(R_{c,0}, \ldots,R_{c,L-1})$, where $L\in\{1,\ldots,L_{\max}\}$.
Training across prefix lengths encourages early entries to preserve the most useful information and later entries to add finer details.
\crrev{After codec pretraining, we freeze the codec and train a lightweight allocation head that predicts, from the written archive, how much each entry contributes to reconstructing its own chunk.
Given a maximum allowed quality drop $\varepsilon$, each chunk drops entries from the end of its prefix while the predicted cumulative loss stays within $\varepsilon$.}
Only retained entries are committed to the archive and made available to subsequent writes (Appendix~\ref{app:write-policy}).

\vspace{-8pt}
\paragraph{Committing and indexing entries.}
At commit time, we pair each retained entry $R_{c,p}$ with a compact landmark $\ell_{c,p}$ (Figure~\ref{fig:method}B).
The reader scores these landmarks to select the entries to decode.
Each landmark records the entry's pose $\mathcal P_{c,p}$ and time $\tau_{c,p}$ and contains $H$ heads, each consisting of a $d$-dimensional summary $m_{c,p,h}$ and an entropy scalar $e_{c,p,h}$:
\begin{equation}
\ell_{c,p}=\left(\{(m_{c,p,h},e_{c,p,h})\}_{h=1}^{H},\mathcal P_{c,p},\tau_{c,p}\right).
\label{eq:landmark}
\end{equation}
Inspired by HiLS~\citep{hils}, we construct each summary head $m_{c,p,h}$ using a learned query that weights the entry's tokens instead of averaging them uniformly.
For each entry position $p$ and head $h$, the query is shared across chunks, while each entry produces its own summary.
PRoPE incorporates the entry's pose into this aggregation.
The head entropy $e_{c,p,h}$, computed from the weights that the learned query assigns to the entry tokens, indicates whether the summary draws broadly from the entry or concentrates on a few tokens (Equations~\ref{eq:landmark-pooling}--\ref{eq:landmark-entropy}).

\vspace{-6pt}
\subsection{Reading Learned Memory Entries}
\vspace{-4pt}
\label{sec:method:read}

The reader receives a target query $q_t=(\mathcal P_t,\tau_t)$ from the downstream module (Figure~\ref{fig:method}C).
Decoding all archived entries into target-view features would require dense attention over the entire archive.
Instead, we introduce \emph{Sparse Landmark Attention (SLA)}, which first scores the compact landmarks to select at most $K$ entries and then decodes only the selected entries into target-view features $r_t$.
The decoder therefore processes at most $K$ memory entries per query, while landmark scoring scales with the number of archived entries.

\vspace{-8pt}
\paragraph{Selecting memory entries.}
In the first stage of SLA, denoted SLA-Select, the reader scores the archived entries for a given target query $q_t$ and selects the $K$ most relevant ones.
Specifically, it constructs learned query vectors from the target camera and compares them via dot products with the learned summary vectors of each landmark, using the head entropies as biases.
A learned scoring function then combines these comparisons with explicit geometric and temporal measurements to produce a relevance score $s_{t,(c,p)}$ between $q_t$ and each archived entry $R_{c,p}$.
The $K$ entries with the highest scores are passed to the second stage of SLA for decoding (Equations~\ref{eq:landmark-query}--\ref{eq:spa-score}).

\vspace{-8pt}
\paragraph{Decoding the selected entries.}
The second stage of SLA, denoted SLA-Decode, uses the context decoder to transform the selected entries into a spatial grid of target-view features $r_t$ for query $q_t$.
The decoder operates on learned target-view tokens whose attention is conditioned on the target camera pose and time.
Appendix~\ref{app:decoder-init} details target-token initialization.
In the first four layers, each target-view token attends separately to each selected entry, and the resulting outputs are combined using normalized mixture weights derived from the relevance scores $s_{t,(c,p)}$ (Equation~\ref{eq:spa-read}).
These weights are shared across the four layers, attention heads, and target-view token positions.
In the remaining eight layers, the tokens from all selected entries form a single set over which attention is jointly normalized, allowing their contributions to vary across layers, heads, and target positions.
Table~\ref{tab:components}b compares shared weighting, standard attention, and our hybrid design.

\vspace{-8pt}
\paragraph{Learning retrieval.}
Although top-$K$ selection is discrete, the relevance scores $s_{t, (c,p)}$ of the selected entries determine the differentiable mixture weights used in SLA-Decode, allowing gradients to propagate through the scoring mechanism.
Moreover, relevance-score computation is normalized over the full archive, so each selected score depends on all landmark logits, allowing gradients to reach unselected landmarks.
To additionally train the full token representations of unselected entries, we occasionally replace a selected entry with an unselected one during training.
Appendix~\ref{app:spa-theory} provides additional details and analysis.

\vspace{-6pt}
\subsection{Training and Video Generation}
\vspace{-4pt}
\label{sec:method:training}
\label{sec:method:integration}

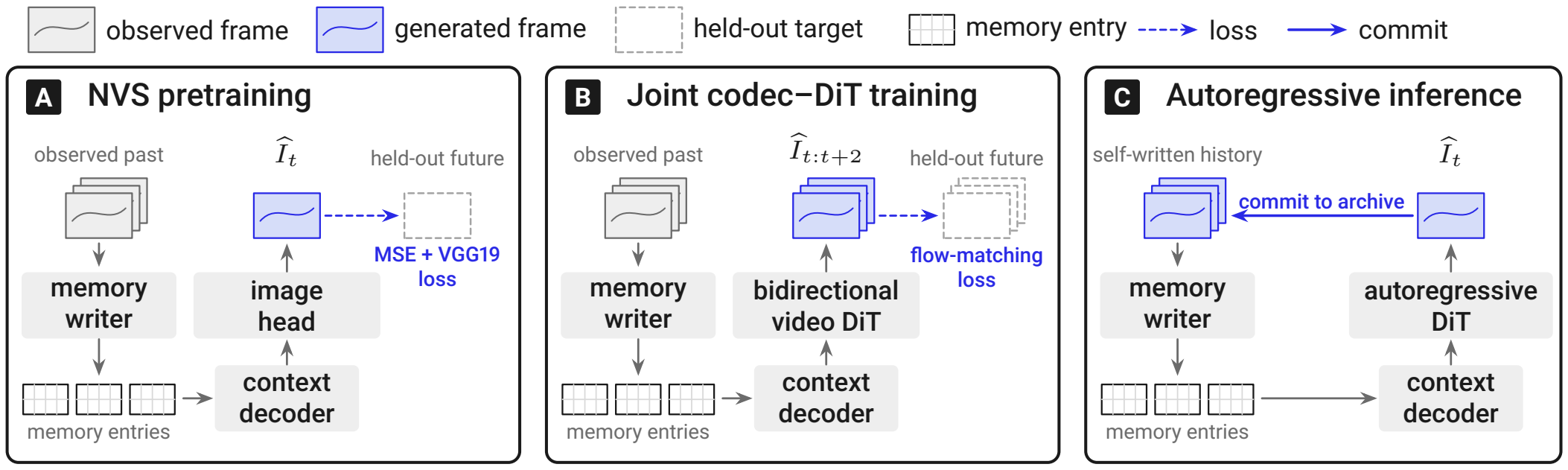
\begin{figure}[!t]
\centering
\resizebox{\linewidth}{!}{\providecommand{\rev}[1]{{\color{blue}#1}}
\providecommand{\fsA}{}\providecommand{\fsB}{}\providecommand{\fsC}{}\providecommand{\fsD}{}%
\renewcommand{\fsA}{\fontsize{7}{8.4}\selectfont}%
\renewcommand{\fsB}{\fontsize{8.5}{10}\selectfont}%
\renewcommand{\fsC}{\fontsize{6.5}{7.8}\selectfont}%
\renewcommand{\fsD}{\fontsize{5.5}{6.6}\selectfont}%
\providecommand{\tf}{}\ifdefined\roboto\renewcommand{\tf}{\roboto}\else\renewcommand{\tf}{\sffamily}\fi%
\providecommand{\tfm}{}\renewcommand{\tfm}{\tf\fontseries{sb}\selectfont}%
\begin{tikzpicture}[x=1cm,y=1cm,font=\tf\fsA,line cap=round,line join=round,
  >={Stealth[length=1.6mm,width=1.2mm]}]
  \definecolor{ink}{HTML}{1A1A1A}
  \definecolor{g2}{HTML}{6B6B6B}
  \definecolor{g3}{HTML}{A3A3A3}
  \definecolor{g4}{HTML}{D9D9D9}
  \definecolor{g5}{HTML}{EEEEEE}
  \definecolor{acc}{HTML}{2929E6}
  \definecolor{accl}{HTML}{D6DDF9}

  \tikzset{
    panel/.style={rounded corners=3pt,line width=.8pt,fill=white,draw=ink},
    ptitle/.style={font=\tfm\fsB,text=ink,anchor=west,inner xsep=2pt,inner ysep=1pt,fill=white},
    tag/.style={fill=ink,text=white,font=\tf\bfseries\fsA,inner sep=0pt,
      minimum size=3.3mm,rounded corners=.8pt,anchor=west},
    note/.style={font=\tf\fsD,text=g2,inner sep=0pt,align=center},
    lbl/.style={font=\tf\fsA,text=ink,inner sep=0pt},
    blk/.style={fill=g5,draw=none,rounded corners=1.5pt,align=center,inner xsep=4pt,inner ysep=2pt,
      minimum height=.62cm,font=\tfm\fsA,text=ink},
    flow/.style={->,draw=g2,line width=.55pt},
    loss/.style={->,draw=acc,line width=.55pt,dash pattern=on 1.6pt off 1.2pt},
    commit/.style={->,draw=acc,line width=.7pt},
    alab/.style={font=\tfm\fsD,text=acc,inner sep=0pt,align=center},
  }

  \newcommand{\MLFrames}[4]{%
    \begin{scope}[shift={(#1,#2)}]
      \pgfmathtruncatemacro{\nmax}{#3-1}
      \foreach \i in {\nmax,...,0}{
        \pgfmathsetmacro{\o}{\i*.07}
        \ifnum\pdfstrcmp{#4}{gen}=0
          \path[fill=accl,draw=acc,line width=.45pt] (\o,\o) rectangle (\o+.62,\o+.42);
          \draw[acc,line width=.4pt]
            (\o+.06,\o+.16) .. controls (\o+.22,\o+.34) and (\o+.40,\o+.12) .. (\o+.56,\o+.28);
        \else
          \path[fill=g5,draw=g2,line width=.45pt] (\o,\o) rectangle (\o+.62,\o+.42);
          \draw[g2,line width=.4pt]
            (\o+.06,\o+.16) .. controls (\o+.22,\o+.34) and (\o+.40,\o+.12) .. (\o+.56,\o+.28);
        \fi}
    \end{scope}}
  \newcommand{\MLTarget}[3]{%
    \begin{scope}[shift={(#1,#2)}]
      \pgfmathtruncatemacro{\nmax}{#3-1}
      \foreach \i in {\nmax,...,0}{
        \pgfmathsetmacro{\o}{\i*.07}
        \path[fill=white,draw=g3,dash pattern=on 1.5pt off 1.1pt,line width=.5pt]
          (\o,\o) rectangle (\o+.62,\o+.42);}
    \end{scope}}
  \newcommand{\MLPage}[2]{%
    \begin{scope}[shift={(#1,#2)}]
      \path[fill=white,draw=ink,line width=.45pt] (0,0) rectangle (.42,.28);
      \foreach \xx in {.105,.21,.315}{\draw[g4,line width=.35pt] (\xx,0) -- (\xx,.28);}
      \draw[g4,line width=.35pt] (0,.14) -- (.42,.14);
    \end{scope}}

  \path[use as bounding box] (0,.80) rectangle (14.55,5.30);

  \MLFrames{.20}{4.69}{1}{obs}   \node[lbl,anchor=west] at (.92,4.90) {observed frame};
  \MLFrames{2.90}{4.69}{1}{gen}  \node[lbl,anchor=west] at (3.62,4.90) {generated frame};
  \MLTarget{5.70}{4.69}{1}       \node[lbl,anchor=west] at (6.42,4.90) {held-out target};
  \MLPage{8.45}{4.76}            \node[lbl,anchor=west] at (8.97,4.90) {memory entry};
  \draw[loss] (10.60,4.90) -- (11.15,4.90);   \node[lbl,anchor=west] at (11.25,4.90) {loss};
  \draw[commit] (12.00,4.90) -- (12.55,4.90); \node[lbl,anchor=west] at (12.65,4.90) {commit};

  \newcommand{\MLStage}[8]{%
    \path[panel] (0,.85) rectangle (#6,4.55);
    \node[tag] (t) at (.17,4.27) {#1};
    \node[ptitle] at ($(t.east)+(.16,0)$) {#2};
    \node[note,anchor=south] at (.86,3.62) {#4};
    \MLFrames{.55}{2.95}{3}{#3}
    \draw[flow] (.86,2.90) -- (.86,2.68);
    \node[blk,minimum width=1.45cm] (enc) at (.86,2.32) {memory\\writer};
    \draw[flow] (enc.south) -- (.86,1.66);
    \MLPage{.15}{1.30}\MLPage{.65}{1.30}\MLPage{1.15}{1.30}
    \node[note,anchor=north] at (.86,1.22) {memory entries};
    \draw[flow] (1.65,1.45) -- (1.93+#8,1.45);
    \node[blk,minimum width=1.35cm] (cd) at (2.62+#8,1.45) {context\\decoder};
    \node[blk,minimum width=1.75cm] (head) at (2.62+#8,2.32) {#5};
    \draw[flow] (cd.north) -- (head.south);
    \draw[flow] (head.north) -- (2.62+#8,2.90);
    \MLFrames{2.31+#8}{2.95}{#7}{gen}
  }

  \begin{scope}[shift={(0,0)}]
    \MLStage{A}{NVS pretraining}{obs}{observed past}{image\\head}{4.80}{1}{0}
    \node[lbl,anchor=south] at (2.62,3.62) {$\widehat I_t$};
    \node[note,anchor=south] at (4.03,3.62) {held-out future};
    \MLTarget{3.72}{2.95}{1}
    \draw[loss] (2.98,3.16) -- (3.67,3.16);
    \node[alab,anchor=north] at (4.03,2.88) {MSE + VGG19\\loss};
  \end{scope}

  \begin{scope}[shift={(5.05,0)}]
    \MLStage{B}{Joint codec--DiT training}{obs}{observed past}{bidirectional\\video DiT}{4.80}{3}{0}
    \node[lbl,anchor=south] at (2.62,3.62) {$\widehat I_{t:t+2}$};
    \node[note,anchor=south] at (4.03,3.62) {held-out future};
    \MLTarget{3.72}{2.95}{3}
    \draw[loss] (3.12,3.16) -- (3.67,3.16);
    \node[alab,anchor=north] at (4.03,2.88) {flow-matching\\loss};
  \end{scope}

  \begin{scope}[shift={(10.10,0)}]
    \MLStage{C}{Autoregressive inference}{gen}{self-written history}{autoregressive\\DiT}{4.45}{1}{.80}
    \node[lbl,anchor=south] at (3.42,3.62) {$\widehat I_t$};
    \draw[commit] (3.06,3.16) -- (1.36,3.16);
    \node[alab,anchor=south] at (2.21,3.22) {commit to archive};
  \end{scope}
\end{tikzpicture}}
\vspace{-20pt}
\caption{Training and autoregressive generation framework.
\textbf{(A)} Future-view reconstruction pretrains the codec; VAE-latent adaptation then aligns its output with the generator.
\textbf{(B)} The codec and bidirectional video DiT train jointly under the flow-matching objective.
\textbf{(C)} An autoregressive DiT generates from its stored history and commits completed chunks before generating the next chunk.}
\vspace{-8pt}
\label{fig:memory-loop}
\end{figure}

\paragraph{Memory-codec pretraining.}
We pretrain the memory codec independently of the video diffusion model through future-view reconstruction (Figure~\ref{fig:memory-loop}A).
The writer constructs an archive from observed video chunks, excluding the held-out target view.
Given only the target pose and time, the reader produces target-view features $r_t$, from which an image head reconstructs the target.
An image MSE loss and a VGG19 perceptual loss (Equation~\ref{eq:codec-loss}) jointly train the writer, reader, and image head.
Training targets include delayed revisits and viewpoint changes, requiring the codec to preserve and retrieve long-term visual information.
By bypassing the video diffusion model, this pretraining task allows us to evaluate retrieval independently of video generation.

\vspace{-8pt}
\paragraph{Training the allocation head.}
\crrev{With the codec frozen, we measure for each entry the PSNR its chunk's own frames lose when the entry is removed.
The allocation head is trained to predict these losses from the stored entries and cameras. At inference, it picks each chunk's prefix from these predictions, so the chunk is never rendered from each candidate prefix to measure the loss (Appendix~\ref{app:write-policy}).}

\vspace{-8pt}
\paragraph{Video-generation integration.}
Before connecting the memory codec to the video diffusion transformer (DiT), we attach a latent head that maps the target-view features $r_t$ to predicted memory latents $\widehat z_t^{\mathrm{mem}}$ in the generator's VAE latent space.
We fine-tune the writer, reader, and latent head with latent and decoded-image losses through the frozen VAE decoder (Figure~\ref{fig:memory-loop}A; Equation~\ref{eq:latent-loss}).
The DiT's patch embedding converts both memory and video latents into tokens, which are concatenated without RGB decoding and re-encoding.
We then jointly train the memory codec and DiT using flow matching, while keeping the VAE frozen (Figure~\ref{fig:memory-loop}B; Equation~\ref{eq:flow-loss}).

For autoregressive generation, we adapt the video model for causal
generation using the training procedure described in Appendix~\ref{app:data}.
After each chunk is generated, the writer commits it to the archive before generating the next chunk (Figure~\ref{fig:memory-loop}C).

% !TEX root = ../iclr2027_conference.tex
\begingroup
\setlength{\parskip}{3pt plus .5pt minus .5pt}
\setlength{\intextsep}{6pt plus 1pt minus 1pt}
\setlength{\textfloatsep}{8pt plus 1pt minus 1pt}
\setlength{\floatsep}{6pt plus 1pt minus 1pt}
\setlength{\abovecaptionskip}{4pt}
\setlength{\belowcaptionskip}{0pt}
\makeatletter
\renewcommand{\section}{\@startsection{section}{1}{\z@}%
  {-1.5ex plus -.2ex minus -.1ex}{.8ex plus .1ex}%
  {\large\sc\raggedright}}
\renewcommand{\subsection}{\@startsection{subsection}{2}{\z@}%
  {-1.2ex plus -.2ex minus -.1ex}{.6ex plus .1ex}%
  {\normalsize\sc\raggedright}}
\renewcommand{\paragraph}{\@startsection{paragraph}{4}{\z@}%
  {.65ex plus .1ex minus .1ex}{-1em}{\normalsize\bf}}
\makeatother
\section{Experiments}
\label{sec:exp}

In this section, we evaluate how our memory balances revisit consistency, storage, and retrieval efficiency as the observed history grows.
We first study the effects of compression and sparse retrieval on memory reconstruction.
We then ablate the components of SLA and evaluate adaptive storage allocation.
Next, we test generalization and scaling to observation archives spanning nearly two hours without long-context fine-tuning.
Finally, we integrate the memory with video models and compare against prior world models.
For the memory-codec experiments, we reconstruct held-out views using the image head and report full-frame PSNR, SSIM~\citep{ssim}, and LPIPS~\citep{lpips}, averaged within each scene and then across scenes.
The project page presents additional qualitative videos, including challenging dynamic scenes, long-gap revisits, reverse traversals, and U-turns.
Appendices~\ref{app:benchmark}, \ref{app:exp-protocol}, and \ref{app:data} describe the datasets, protocols, and training details.

\subsection{Encoder Compression and Hierarchical Reading}
\label{sec:exp:setup}
\label{sec:exp:components}

Table~\ref{tab:components}a compares encoder and read-mode variants on \rev{64 held-out DL3DV two-loop scenes that were not used for training, validation, or checkpoint selection}.
Each archive is built from \rev{up to} 128 first-loop observations, and 32 targets are sampled across the following 96 second-loop frames, excluding targets within 32 frames of memory.

\begin{table}[t]
\centering
\caption{\textbf{Memory codec ablations}.
\textbf{(a)} Encoder compression and dense versus sparse reading. 
\textbf{(b)} \rev{Entry selection, reading $K$ of 64 entries (LPIPS at $K{=}12$),} and decoding variants.
\textbf{Bold}/\underline{underline}: best/second; the oracle$^*$ ranks entries by dense-attention mass, needs a dense pass, and is not ranked.}
\label{tab:components}
\scriptsize\setlength{\tabcolsep}{1.8pt}
\begin{minipage}[t]{0.565\linewidth}
\centering\vspace{0pt}
\textbf{(a) Encoder and read mode}\par\smallskip
{\setlength{\tabcolsep}{1.2pt}\renewcommand{\arraystretch}{1.235}\begin{tabularx}{\linewidth}{@{}>{\raggedright\arraybackslash}Xlcccrr@{}}
\toprule
Encoder & Read & PSNR$\uparrow$ & SSIM$\uparrow$ & LPIPS$\downarrow$ & Comp. & Tok. \\
\midrule
\multicolumn{7}{@{}l}{\textit{Stored-RGB reference (LagerNVS)}} \\
16 nearest poses & re-encode & 17.54 & 0.529 & 0.368 & RGB & --- \\
All 128 sources & dense & 17.07 & 0.518 & 0.398 & RGB & --- \\
\midrule
\multicolumn{7}{@{}l}{\textit{Streamable encoders (eight-frame chunks)}} \\
Transformer 1-to-1 & dense & 14.60 & 0.526 & 0.759 & $1\times$ & 196{,}608 \\
Transformer 1-to-1 & SLA ($K{=}4$) & 15.68 & 0.532 & 0.660 & $1\times$ & 6{,}144 \\
Fixed bottleneck & dense & 20.20 & 0.616 & 0.286 & $12\times$ & 16{,}384 \\
Fixed bottleneck & SLA ($K{=}6$) & 20.60 & 0.636 & 0.289 & $12\times$ & 6{,}144 \\
Adaptive bottleneck & dense & \underline{20.89} & \underline{0.641} & \textbf{0.281} & $6\times$ & 32{,}768 \\
\rowcolor{expblue!8}
Adaptive bottleneck & SLA ($K{=}12$) & \textbf{20.91} & \textbf{0.645} & \underline{0.284} & $6\times$ & 6{,}144 \\
\bottomrule
\end{tabularx}}

\end{minipage}\hfill
\begin{minipage}[t]{0.425\linewidth}
\centering\vspace{0pt}
\textbf{(b) Entry selection and decoding}\par\smallskip
\begin{tabularx}{\linewidth}{@{}>{\raggedright\arraybackslash}Xcccc@{}}
\toprule
Rule, PSNR$\uparrow$ at & $K{=}4$ & $K{=}8$ & $K{=}12$ & LPIPS$\downarrow$ \\
\midrule
\multicolumn{5}{@{}l}{\textit{Our codec, rule chosen at test time}} \\
Random entries & 17.75 & 18.93 & 19.41 & 0.364 \\
Uniform stride & 18.29 & 19.57 & 20.00 & 0.331 \\
Nearest pose & \underline{19.82} & \underline{20.52} & \underline{20.79} & \underline{0.287} \\
\rowcolor{expblue!8}
Learned SLA-Select & \textbf{20.23} & \textbf{20.72} & \textbf{20.91} & \textbf{0.284} \\
Attn. oracle$^*$ & 20.23 & 20.76 & 20.94 & 0.282 \\
\midrule
\multicolumn{5}{@{}l}{\textit{Reader in all 12 layers, SLA-Select entries}} \\
SLA-Decode & 19.38 & 19.50 & 19.48 & 0.373 \\
Standard attention & 20.24 & 20.72 & 20.88 & 0.285 \\
\midrule
\multicolumn{5}{@{}l}{\textit{Codec fine-tuned for the rule}} \\
Nearest pose, dense FT & 19.59 & 20.27 & 20.57 & 0.291 \\
Content only, no pose & 19.79 & 20.36 & 20.60 & 0.304 \\
\bottomrule
\end{tabularx}

\end{minipage}
\end{table}

\paragraph{Configurations.}
We compare three streamable encoders under both dense reading and SLA-Select.
All encoders use eight-frame chunks. 
In Transformer 1-to-1, as in LagerNVS, decoding uses the encoded input image-patch tokens, so each chunk stores $8\times1{,}536$ tokens.
In the bottleneck encoders, the decoders instead read from additional learned register tokens.
The fixed and adaptive bottlenecks store four $2\times512$-token and 512-token entries per chunk, respectively.
For the adaptive bottleneck, we retain all four entries at inference in this comparison.
Comp.\ denotes the ratio of stored tokens relative to Transformer 1-to-1.
A dense read processes the entire 128-frame archive of 16 chunks.
SLA instead reads $K$ units of 1,536, 1,024, and 512 tokens, respectively; setting $K{=}4/6/12$ therefore fixes the read budget at 6,144 tokens.
The separate LagerNVS baseline uses its released checkpoint and re-encodes RGB at query time.

\paragraph{Effect of encoder compression.}Both bottlenecks outperform the per-frame (1-to-1) representation under both dense and sparse reading.
For a fixed read budget, compression allows the decoder to access a larger portion of the observed trajectory.
Despite compressing the observations and restricting retrieval, the adaptive bottleneck with SLA achieves the highest PSNR and SSIM among the tested variants.
The bottlenecks also outperform the LagerNVS reference, while encoding each chunk only once at write time avoids LagerNVS's repeated source encoding at query time.

\paragraph{Sparse versus dense reading.}
Across all encoders, the sparse variant improves PSNR over its separately trained dense counterpart while reading fewer tokens.
We hypothesize that this advantage stems from separating retrieval from decoding.
A dense reader must both identify relevant observations and reconstruct the target, whereas SLA-Select first narrows the context, allowing SLA-Decode to focus on reconstruction.
Consistent with this hypothesis, the LagerNVS reference also performs better when reading only nearby source views rather than all observations.

\paragraph{Adaptive storage allocation.}
\label{sec:exp:frontier}
\rev{Oxford Spires covers large outdoor scenes with more fine detail and larger viewpoint changes than the indoor RealEstate10K walkthroughs, so we expect it to require more storage at the same quality drop.
The learned allocations reflect this difference: at a quality drop of approximately 0.5~dB, Oxford Spires keeps 2.28 entries per chunk, compared with 1.86 on RealEstate10K ($2.2\times$ compression; 21/24 clips stay within the margin).
RealEstate10K reaches $4.7\times$ compression with a measured loss of 0.21~dB.
Appendix~\ref{app:extra-ablations} reports the full sweep on 48 held-out clips, including both video generators.}

\subsection{Learning Sparse Retrieval}
\label{sec:exp:retrieval}

\paragraph{Entry selection and decoding.}
\rev{First, we ablate SLA-Select by choosing entries with fixed rules on the same codec (Table~\ref{tab:components}b). 
Since the codec was trained with SLA-Select, these inference-only comparisons still benefit from memory representations jointly optimized with learned retrieval, and therefore do not fully capture the advantage of joint optimization.
SLA-Select beats random, uniform-stride and nearest-pose selection at every $K$ and stays within 0.04\,dB of the dense-attention oracle. Its gain over nearest pose is largest when few entries are read (0.40\,dB at $K{=}4$ vs.\ 0.12\,dB at $K{=}12$), where each selected entry matters more. Second, as an alternative without SLA, we fine-tune the dense-trained codec to read its nearest poses. In this setting, the advantage of SLA-Select is more pronounced, with PSNR improvements of 0.34--0.64\,dB. Third, training SLA without the pose terms in the selection score lowers PSNR by 0.30--0.44\,dB.}
Training SLA-Select requires SLA-Decode, whose relevance-weighted attention provides gradients through the selection scores.
However, once entries are selected, standard attention outperforms SLA weighting throughout the decoder (Table~\ref{tab:components}b).
We therefore use a hybrid decoder: SLA weighting in the first four layers enables training the selection mechanism, while standard attention in the remaining eight layers improves decoding.

\paragraph{Reconstruction-driven retrieval.} Figure~\ref{fig:spa}A and B evaluate whether reconstruction alone can learn effective retrieval without direct supervision of entry relevance.
During training, sparse reconstruction catches up with and eventually outperforms dense reading from the same checkpoint, while agreement with the dense-attention oracle increases. 
Together, these trends show that reconstruction alone learns both effective entry selection and decoding from the selected subset.

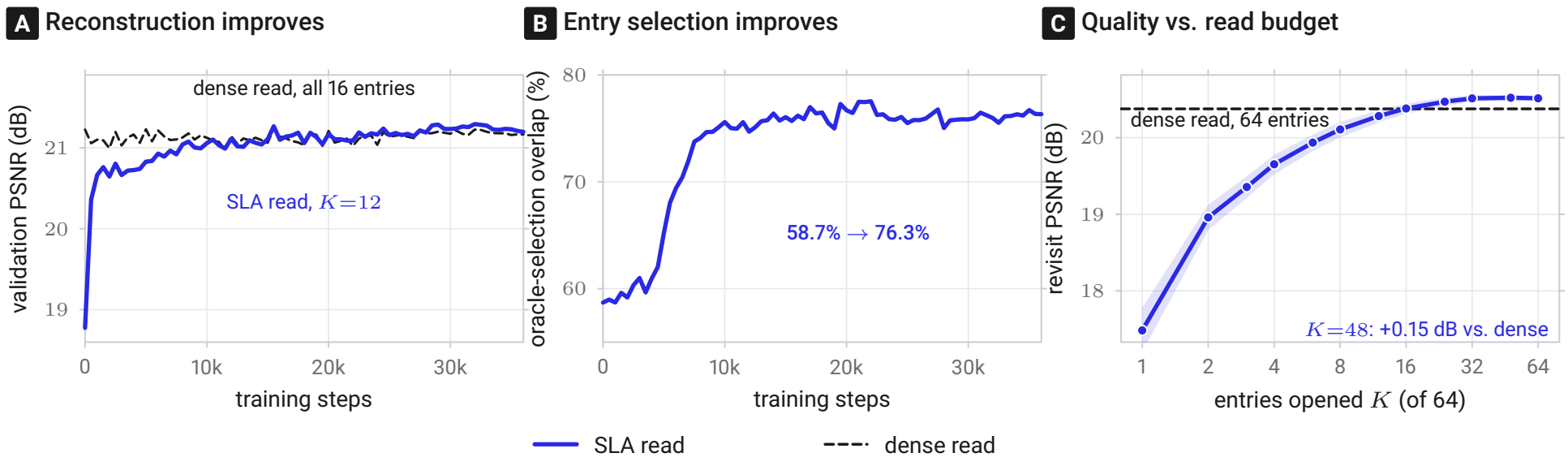
\begin{figure}[!ht]
\centering
\resizebox{0.92\linewidth}{!}{\providecommand{\fsA}{}\providecommand{\fsC}{}\providecommand{\fsD}{}\providecommand{\fsH}{}%
\renewcommand{\fsA}{\fontsize{7.2}{8.6}\selectfont}\renewcommand{\fsC}{\fontsize{6.9}{8.3}\selectfont}%
\renewcommand{\fsD}{\fontsize{6.2}{7.4}\selectfont}\renewcommand{\fsH}{\fontsize{7.6}{9.1}\selectfont}%
\providecommand{\tf}{}\ifdefined\roboto\renewcommand{\tf}{\roboto}\else\renewcommand{\tf}{\sffamily}\fi%
\providecommand{\tfm}{}\renewcommand{\tfm}{\tf\fontseries{sb}\selectfont}%
\pgfplotsset{compat=1.18}%
\begin{tikzpicture}[x=1cm,y=1cm,font=\tf\fsA,line cap=round,line join=round]
  \definecolor{ink}{HTML}{1A1A1A}\definecolor{g2}{HTML}{6B6B6B}\definecolor{g3}{HTML}{A3A3A3}
  \definecolor{g4}{HTML}{D9D9D9}\definecolor{g5}{HTML}{EEEEEE}\definecolor{acc}{HTML}{2929E6}\definecolor{accl}{HTML}{D6DDF9}
  \definecolor{frame}{HTML}{C9CED6}\definecolor{gridc}{HTML}{E6E8EC}\definecolor{keybg}{HTML}{F7F8FA}
  \definecolor{pur}{HTML}{7E63B8}\definecolor{org}{HTML}{C9731A}\definecolor{tea}{HTML}{2A9D8F}\definecolor{ros}{HTML}{D1495B}
  \tikzset{
    tag/.style={fill=ink,text=white,font=\tf\bfseries\fsA,inner sep=0pt,minimum size=3.5mm,rounded corners=.9pt,anchor=west},
    head/.style={font=\tfm\fsH,text=ink,anchor=west,inner sep=0pt},
    lbl/.style={font=\tf\fsC,text=ink,inner sep=0pt},
    sub/.style={font=\tf\fsD,text=g2,inner sep=0pt},
    key/.style={font=\tf\fsD,text=ink,inner sep=0pt,anchor=west},
    keyframe/.style={draw=frame,fill=keybg,rounded corners=2.2pt,line width=.45pt},
    thumb/.style={inner sep=0pt,outer sep=0pt,draw=g4,line width=.4pt,anchor=south west},
    ours/.style={draw=acc,line width=1.3pt,mark=*,mark size=1.9pt,mark options={fill=acc,draw=white,line width=.5pt,solid}},
    oursd/.style={draw=acc,line width=1.0pt,dash pattern=on 2.6pt off 1.6pt,mark=o,mark size=1.8pt,mark options={draw=acc,line width=.7pt,fill=white,solid}},
    inks/.style={draw=ink,line width=.95pt,mark=square*,mark size=1.55pt,mark options={fill=ink,draw=white,line width=.45pt,solid}},
    inkd/.style={draw=ink,line width=.85pt,dash pattern=on 2.6pt off 1.6pt,mark=square,mark size=1.5pt,mark options={draw=ink,fill=white,line width=.65pt,solid}},
    pur/.style={draw=pur,line width=.95pt,mark=diamond*,mark size=2.1pt,mark options={fill=pur,draw=white,line width=.45pt,solid}},
    purd/.style={draw=pur,line width=.85pt,dash pattern=on 2.6pt off 1.6pt,mark=diamond,mark size=2.0pt,mark options={draw=pur,fill=white,line width=.65pt,solid}},
    org/.style={draw=org,line width=.95pt,mark=triangle*,mark size=1.9pt,mark options={fill=org,draw=white,line width=.45pt,solid}},
    orgd/.style={draw=org,line width=.85pt,dash pattern=on 2.6pt off 1.6pt,mark=triangle,mark size=1.85pt,mark options={draw=org,fill=white,line width=.65pt,solid}},
    tea/.style={draw=tea,line width=.95pt,mark=pentagon*,mark size=1.9pt,mark options={fill=tea,draw=white,line width=.45pt,solid}},
    tead/.style={draw=tea,line width=.85pt,dash pattern=on 2.6pt off 1.6pt,mark=pentagon,mark size=1.85pt,mark options={draw=tea,fill=white,line width=.65pt,solid}},
    ros/.style={draw=ros,line width=.95pt,mark=*,mark size=1.7pt,mark options={fill=ros,draw=white,line width=.45pt,solid}},
    rosd/.style={draw=ros,line width=.85pt,dash pattern=on 2.6pt off 1.6pt,mark=o,mark size=1.65pt,mark options={draw=ros,fill=white,line width=.65pt,solid}},
    gtwo/.style={pur},gtwod/.style={purd},gthree/.style={org},gthreed/.style={orgd},
    oom/.style={only marks,mark=x,mark size=2.4pt,mark options={line width=.9pt}},
  }
  \pgfplotsset{
    panel/.style={width=3.15cm,height=2.85cm,scale only axis=true,axis lines=box,axis line style={draw=frame,line width=.5pt},
      axis background/.style={fill=white},
      tick style={draw=frame,line width=.5pt},tick align=outside,major tick length=1.5pt,
      ticklabel style={font=\tf\fsD,text=g2},label style={font=\tf\fsC,text=ink},
      xlabel style={yshift=2pt},ylabel style={yshift=-3pt},
      grid=major,grid style={draw=gridc,line width=.4pt},clip=false,every axis plot/.append style={line cap=round},
      error bars/error bar style={line width=.55pt},error bars/error mark options={rotate=90,mark size=.8pt,line width=.55pt}},
  }
  \node[tag] at (0.00,4.35) {A}; \node[head] at (0.42,4.35) {Reconstruction improves};
  \begin{axis}[panel,width=4.68cm,at={(0.85cm,.95cm)},xmin=0,xmax=36000,xtick={0,10000,20000,30000},xticklabels={0,10k,20k,30k},scaled x ticks=false,ymin=18.6,ymax=21.9,ytick={19,20,21},
      xlabel={training steps},ylabel={validation PSNR (dB)}]
    \addplot[inkd,mark=none,line width=.75pt] coordinates {(1,21.225) (500,21.056) (1000,21.101) (1500,21.092) (2000,20.995) (2500,21.196) (3000,21.029) (3500,21.127) (4000,21.164) (4500,21.061) (5000,21.229) (5500,21.080) (6000,21.214) (6500,21.141) (7000,21.096) (7500,21.103) (8000,21.127) (8500,21.178) (9000,21.102) (9500,21.153) (10000,21.124) (10500,21.091) (11000,21.072) (11500,20.978) (12000,21.145) (12500,21.048) (13000,21.115) (13500,21.094) (14000,21.124) (14500,21.094) (15000,21.062) (15500,21.237) (16000,21.144) (16500,21.117) (17000,21.083) (17500,21.067) (18000,21.033) (18500,21.175) (19000,21.161) (19500,21.024) (20000,21.208) (20500,21.065) (21000,21.085) (21500,21.114) (22000,21.024) (22500,21.114) (23000,21.150) (23500,21.150) (24000,21.037) (24500,21.194) (25000,21.138) (25500,21.150) (26000,21.161) (26500,21.137) (27000,21.120) (27500,21.208) (28000,21.176) (28500,21.181) (29000,21.199) (29500,21.186) (30000,21.174) (30500,21.212) (31000,21.172) (31500,21.161) (32000,21.225) (32500,21.221) (33000,21.197) (33500,21.182) (34000,21.180) (34500,21.180) (35000,21.158) (35500,21.166) (36000,21.165)};
    \addplot[ours,mark=none] coordinates {(1,18.776) (500,20.361) (1000,20.666) (1500,20.761) (2000,20.645) (2500,20.804) (3000,20.663) (3500,20.718) (4000,20.725) (4500,20.739) (5000,20.829) (5500,20.837) (6000,20.929) (6500,20.891) (7000,20.965) (7500,20.919) (8000,21.040) (8500,21.077) (9000,21.003) (9500,20.993) (10000,21.057) (10500,21.102) (11000,21.032) (11500,20.990) (12000,21.112) (12500,21.019) (13000,21.011) (13500,21.092) (14000,21.062) (14500,21.041) (15000,21.106) (15500,21.266) (16000,21.098) (16500,21.139) (17000,21.152) (17500,21.187) (18000,21.058) (18500,21.186) (19000,21.132) (19500,21.044) (20000,21.169) (20500,21.106) (21000,21.105) (21500,21.089) (22000,21.089) (22500,21.190) (23000,21.135) (23500,21.180) (24000,21.163) (24500,21.238) (25000,21.156) (25500,21.183) (26000,21.158) (26500,21.172) (27000,21.143) (27500,21.215) (28000,21.189) (28500,21.277) (29000,21.287) (29500,21.233) (30000,21.232) (30500,21.238) (31000,21.263) (31500,21.256) (32000,21.293) (32500,21.284) (33000,21.274) (33500,21.226) (34000,21.221) (34500,21.234) (35000,21.229) (35500,21.209) (36000,21.197)};
    \node[sub,anchor=north,text=ink] at (axis cs:18000,21.85) {dense read, all 16 entries};
    \node[sub,anchor=north,text=acc] at (axis cs:18000,20.45) {SLA read, $K{=}12$};
  \end{axis}
  \node[tag] at (5.53,4.35) {B}; \node[head] at (5.95,4.35) {Entry selection improves};
  \begin{axis}[panel,width=4.68cm,at={(6.38cm,.95cm)},xmin=0,xmax=36000,xtick={0,10000,20000,30000},xticklabels={0,10k,20k,30k},scaled x ticks=false,ymin=55,ymax=80,ytick={60,70,80},
      xlabel={training steps},ylabel={oracle-selection overlap (\%)}]
    \addplot[ours,mark=none] coordinates {(1,58.70) (500,58.98) (1000,58.71) (1500,59.61) (2000,59.18) (2500,60.32) (3000,61.00) (3500,59.65) (4000,60.95) (4500,62.03) (5000,65.22) (5500,68.03) (6000,69.43) (6500,70.39) (7000,71.92) (7500,73.76) (8000,74.11) (8500,74.66) (9000,74.67) (9500,75.11) (10000,75.59) (10500,75.02) (11000,74.97) (11500,75.58) (12000,74.69) (12500,75.11) (13000,75.67) (13500,75.76) (14000,76.39) (14500,75.73) (15000,76.05) (15500,75.69) (16000,76.19) (16500,75.86) (17000,76.99) (17500,76.40) (18000,76.48) (18500,75.49) (19000,74.99) (19500,77.28) (20000,76.69) (20500,76.44) (21000,77.49) (21500,77.46) (22000,77.54) (22500,76.25) (23000,76.32) (23500,75.86) (24000,75.81) (24500,76.07) (25000,75.49) (25500,75.78) (26000,75.77) (26500,75.92) (27000,76.34) (27500,76.77) (28000,75.03) (28500,75.75) (29000,75.81) (29500,75.85) (30000,75.84) (30500,75.96) (31000,76.47) (31500,76.23) (32000,75.97) (32500,75.52) (33000,76.13) (33500,76.16) (34000,76.32) (34500,76.20) (35000,76.71) (35500,76.35) (36000,76.33)};
    \node[sub,anchor=north west,text=acc,font=\tfm\fsD] at (axis cs:15000,66) {58.7\% $\rightarrow$ 76.3\%};
  \end{axis}
  \node[tag] at (11.06,4.35) {C}; \node[head] at (11.48,4.35) {Quality vs. read budget};
  \begin{axis}[panel,width=4.68cm,at={(11.91cm,.95cm)},xmode=log,log basis x=2,xmin=0.8,xmax=80,xtick={1,2,4,8,16,32,64},xticklabels={1,2,4,8,16,32,64},
      ymin=17.33,ymax=20.82,minor tick num=0,clip=true,
      xlabel={entries opened $K$ (of 64)},ylabel={revisit PSNR (dB)}]
    \addplot[inkd,mark=none] coordinates {(0.8,20.377) (80,20.377)};
    \addplot[draw=none,fill=acc,fill opacity=0.14,forget plot] coordinates {(1,17.200) (2,18.794) (3,19.211) (4,19.523) (6,19.824) (8,20.006) (12,20.199) (16,20.313) (24,20.413) (32,20.472) (48,20.486) (64,20.482) (64,20.549) (48,20.559) (32,20.556) (24,20.523) (16,20.447) (12,20.362) (8,20.204) (6,20.041) (4,19.775) (3,19.497) (2,19.123) (1,17.778)};
    \addplot[ours,mark size=1.5pt] coordinates {(1,17.483) (2,18.959) (3,19.356) (4,19.653) (6,19.936) (8,20.108) (12,20.283) (16,20.382) (24,20.470) (32,20.514) (48,20.522) (64,20.515)};
    \node[sub,anchor=north west,text=ink] at (axis cs:0.88,20.357) {dense read, 64 entries};
    \node[sub,anchor=south east,text=acc] at (axis cs:72,17.393) {$K{=}48$: +0.15 dB vs.\ dense};
  \end{axis}
  \begin{scope}[shift={(0,-.22)}]
    \draw[ours] (5.65,0.08) -- (6.10,0.08); \node[key,font=\tf\fsC] at (6.28,0.08) {SLA read};
    \draw[inkd] (8.75,0.08) -- (9.20,0.08); \node[key,font=\tf\fsC] at (9.38,0.08) {dense read};
  \end{scope}
\end{tikzpicture}}
\caption{
\textbf{Learning sparse retrieval.}
\textbf{(A)} Sparse reconstruction improves during training and approaches dense reading.
\textbf{(B)} Agreement between SLA-Select and the dense-attention top-$K$ oracle increases during training.
\textbf{(C)} Reconstruction quality improves with the read budget $K$ and saturates near dense-read performance.
}
\label{fig:spa}
\end{figure}

\paragraph{Effect of read budget.}
In Figure~\ref{fig:spa}C, we vary the read budget ($K$) at inference using the same trained model.
The default $K{=}12$ approaches dense-read quality while opening less than one fifth of the archive, and $K{=}16$ matches it.
Quality then saturates as more entries are opened, showing that a small read budget captures most of the useful information without decoding the full archive.

\subsection{Generalization to Long Contexts}
\label{sec:exp:hourscale}

We test whether the codec generalizes beyond its training horizon by building KITTI-360 archives~\citep{kitti360} from nearly two hours of observations combined across independent drives, without long-context fine-tuning.
During training, the codec sees at most 128 observations.

\begin{figure}[!t]
\centering
\resizebox{\linewidth}{!}{\providecommand{\fsA}{}\providecommand{\fsC}{}\providecommand{\fsD}{}\providecommand{\fsH}{}%
\renewcommand{\fsA}{\fontsize{9}{10.8}\selectfont}\renewcommand{\fsC}{\fontsize{9}{10.8}\selectfont}%
\renewcommand{\fsD}{\fontsize{8.8}{10.6}\selectfont}\renewcommand{\fsH}{\fontsize{9.5}{11.4}\selectfont}%
\providecommand{\tf}{}\ifdefined\roboto\renewcommand{\tf}{\roboto}\else\renewcommand{\tf}{\sffamily}\fi%
\providecommand{\tfm}{}\renewcommand{\tfm}{\tf\fontseries{sb}\selectfont}%
\pgfplotsset{compat=1.18}%
\begin{tikzpicture}[x=1cm,y=1cm,font=\tf\fsA,line cap=round,line join=round]
  \definecolor{ink}{HTML}{1A1A1A}\definecolor{g2}{HTML}{6B6B6B}\definecolor{g3}{HTML}{A3A3A3}
  \definecolor{g4}{HTML}{D9D9D9}\definecolor{g5}{HTML}{EEEEEE}\definecolor{acc}{HTML}{2929E6}\definecolor{accl}{HTML}{D6DDF9}
  \definecolor{frame}{HTML}{C9CED6}\definecolor{gridc}{HTML}{E6E8EC}\definecolor{keybg}{HTML}{F7F8FA}
  \definecolor{pur}{HTML}{7E63B8}\definecolor{org}{HTML}{C9731A}\definecolor{tea}{HTML}{2A9D8F}\definecolor{ros}{HTML}{D1495B}
  \tikzset{
    tag/.style={fill=ink,text=white,font=\tf\bfseries\fsA,inner sep=0pt,minimum size=3.5mm,rounded corners=.9pt,anchor=west},
    head/.style={font=\tfm\fsH,text=ink,anchor=west,inner sep=0pt},
    lbl/.style={font=\tf\fsC,text=ink,inner sep=0pt},
    sub/.style={font=\tf\fsD,text=g2,inner sep=0pt},
    key/.style={font=\tf\fsD,text=ink,inner sep=0pt,anchor=west},
    keyframe/.style={draw=frame,fill=keybg,rounded corners=2.2pt,line width=.45pt},
    thumb/.style={inner sep=0pt,outer sep=0pt,draw=g4,line width=.4pt,anchor=south west},
    ours/.style={draw=acc,line width=1.3pt,mark=*,mark size=1.9pt,mark options={fill=acc,draw=white,line width=.5pt,solid}},
    oursd/.style={draw=acc,line width=1.0pt,dash pattern=on 2.6pt off 1.6pt,mark=o,mark size=1.8pt,mark options={draw=acc,line width=.7pt,fill=white,solid}},
    inks/.style={draw=ink,line width=.95pt,mark=square*,mark size=1.55pt,mark options={fill=ink,draw=white,line width=.45pt,solid}},
    inkd/.style={draw=ink,line width=.85pt,dash pattern=on 2.6pt off 1.6pt,mark=square,mark size=1.5pt,mark options={draw=ink,fill=white,line width=.65pt,solid}},
    pur/.style={draw=pur,line width=.95pt,mark=diamond*,mark size=2.1pt,mark options={fill=pur,draw=white,line width=.45pt,solid}},
    purd/.style={draw=pur,line width=.85pt,dash pattern=on 2.6pt off 1.6pt,mark=diamond,mark size=2.0pt,mark options={draw=pur,fill=white,line width=.65pt,solid}},
    org/.style={draw=org,line width=.95pt,mark=triangle*,mark size=1.9pt,mark options={fill=org,draw=white,line width=.45pt,solid}},
    orgd/.style={draw=org,line width=.85pt,dash pattern=on 2.6pt off 1.6pt,mark=triangle,mark size=1.85pt,mark options={draw=org,fill=white,line width=.65pt,solid}},
    tea/.style={draw=tea,line width=.95pt,mark=pentagon*,mark size=1.9pt,mark options={fill=tea,draw=white,line width=.45pt,solid}},
    tead/.style={draw=tea,line width=.85pt,dash pattern=on 2.6pt off 1.6pt,mark=pentagon,mark size=1.85pt,mark options={draw=tea,fill=white,line width=.65pt,solid}},
    ros/.style={draw=ros,line width=.95pt,mark=*,mark size=1.7pt,mark options={fill=ros,draw=white,line width=.45pt,solid}},
    rosd/.style={draw=ros,line width=.85pt,dash pattern=on 2.6pt off 1.6pt,mark=o,mark size=1.65pt,mark options={draw=ros,fill=white,line width=.65pt,solid}},
    gtwo/.style={pur},gtwod/.style={purd},gthree/.style={org},gthreed/.style={orgd},
    oom/.style={only marks,mark=x,mark size=2.4pt,mark options={line width=.9pt}},
  }
  \pgfplotsset{
    panel/.style={width=3.15cm,height=2.5cm,scale only axis=true,axis lines=box,axis line style={draw=frame,line width=.5pt},
      axis background/.style={fill=white},
      tick style={draw=frame,line width=.5pt},tick align=outside,major tick length=1.5pt,
      ticklabel style={font=\tf\fsD,text=g2},label style={font=\tf\fsC,text=ink},
      xlabel style={yshift=2pt},ylabel style={yshift=-3pt},
      grid=major,grid style={draw=gridc,line width=.4pt},clip=false,every axis plot/.append style={line cap=round},
      error bars/error bar style={line width=.55pt},error bars/error mark options={rotate=90,mark size=.8pt,line width=.55pt}},
  }
  \tikzset{
    onec/.style={draw=tea,line width=.85pt,dash pattern=on .6pt off 1.4pt,mark=none},
  }
  \node[tag] at (0.00,4.00) {A}; \node[head] at (0.42,4.00) {Revisit quality};
  \begin{axis}[panel,width=4.42cm,at={(0.85cm,.95cm)},xmode=log,xmin=.009,xmax=2.2,xtick={.01,.1,1},xticklabels={0.01,0.1,1},minor tick num=0,ymin=8,ymax=18.6,ytick={8,10,12,14,16,18},
      xlabel={archive duration (h)},ylabel={revisit PSNR (dB)}]
    \addplot[ours,mark size=1.2pt] coordinates {(0.0112,17.340) (0.0212,17.349) (0.0412,17.348) (0.0712,17.338) (0.1312,17.343) (0.2512,17.333) (0.5112,17.325) (1.0112,17.354) (1.5112,17.336)};
    \addplot[inkd,mark size=1.2pt] coordinates {(0.0112,9.674) (0.0212,9.520) (0.0412,9.514) (0.0712,9.586) (0.1312,9.626) (0.2512,9.597) (0.5112,9.561)};
    \addplot[tea,mark size=1.3pt] coordinates {(0.0112,13.376) (0.0117,13.861) (0.0121,13.813) (0.0131,13.782) (0.0149,13.697) (0.0186,13.638)};
    \addplot[rosd,mark size=1.3pt] coordinates {(0.0112,11.219) (0.0117,9.694) (0.0121,9.652) (0.0131,9.454) (0.0149,9.480) (0.0186,9.472)};
    \addplot[oom,draw=ink] coordinates {(1.0112,9.561)};
    \node[sub,anchor=south east] at (axis cs:1.0112,9.811) {OOM};
    \node[sub,anchor=south west,text=acc] at (axis cs:.018,17.65) {17.3 dB};
  \end{axis}
  \node[tag] at (5.67,4.00) {B}; \node[head] at (6.09,4.00) {Query latency};
  \begin{axis}[panel,width=4.42cm,at={(6.52cm,.95cm)},xmode=log,xmin=.009,xmax=2.2,xtick={.01,.1,1},xticklabels={0.01,0.1,1},minor tick num=0,ymode=log,ymin=10,ymax=20000,ytick={10,30,100,300,1000,3000,10000},yticklabels={10,30,100,300,1k,3k,10k},
      xlabel={archive duration (h)},ylabel={ms per query}]
    \addplot[ours,mark size=1.1pt] coordinates {(0.0112,18.35) (0.0693,18.4) (0.5916,18.6) (1.6446,19.0)};
    \addplot[inkd] coordinates {(0.0112,317.3) (0.0693,1293.9) (0.5916,9151.0)};
    \addplot[oom,draw=ink] coordinates {(1.6446,9151.0)};
    \node[sub,anchor=south east] at (axis cs:1.6446,11438.8) {OOM};
    \node[sub,anchor=south west,text=acc] at (axis cs:.018,21) {SLA: 19 ms};
    \node[sub,anchor=south east] at (axis cs:.30,3364.0) {dense read};
  \end{axis}
  \node[tag] at (11.34,4.00) {C}; \node[head] at (11.76,4.00) {Archive storage};
  \begin{axis}[panel,width=4.42cm,at={(12.19cm,.95cm)},xmode=log,xmin=.009,xmax=2.2,xtick={.01,.1,1},xticklabels={0.01,0.1,1},minor tick num=0,ymode=log,ymin=.08,ymax=200,ytick={.1,1,10,100},yticklabels={0.1,1,10,100},
      xlabel={archive duration (h)},ylabel={GiB (BF16)}]
    \addplot[onec] coordinates {(0.0112,0.853) (0.0115,0.870) (0.0117,0.888) (0.0119,0.905) (0.0122,0.923) (0.0126,0.958) (0.0131,0.993) (0.0140,1.063) (0.0150,1.134) (0.0168,1.274) (0.0187,1.415) (0.0224,1.696) (0.0261,1.978) (0.0335,2.540) (0.0410,3.103) (0.0693,5.247) (0.1273,9.642) (0.2434,18.431) (0.4756,36.009) (0.5916,44.798) (0.9398,71.165) (1.6446,124.532)};
    \addplot[ours,mark size=1.1pt] coordinates {(0.0112,0.142) (0.0115,0.145) (0.0117,0.148) (0.0119,0.151) (0.0122,0.154) (0.0126,0.160) (0.0131,0.166) (0.0140,0.177) (0.0150,0.189) (0.0168,0.212) (0.0187,0.236) (0.0224,0.283) (0.0261,0.330) (0.0335,0.423) (0.0410,0.517) (0.0693,0.875) (0.1273,1.607) (0.2434,3.072) (0.4756,6.001) (0.5916,7.466) (0.9398,11.861) (1.6446,20.755)};
    \node[sub,anchor=north west,text=tea,align=left] at (axis cs:.012,150) {1-to-1 archive};
    \node[sub,anchor=north east,text=acc] at (axis cs:1.9,4.57) {adaptive};
  \end{axis}
  \begin{scope}[shift={(0,-.22)}]
    \draw[ours] plot[mark indices={2}] coordinates {(0.50,0.08) (0.71,0.08) (0.92,0.08)}; \node[key] at (1.10,0.08) {Bottleneck, SLA};
    \draw[inkd] plot[mark indices={2}] coordinates {(4.70,0.08) (4.91,0.08) (5.12,0.08)}; \node[key] at (5.30,0.08) {Bottleneck, dense};
    \draw[tea] plot[mark indices={2}] coordinates {(8.90,0.08) (9.11,0.08) (9.32,0.08)}; \node[key] at (9.50,0.08) {1-to-1, SLA};
    \draw[rosd] plot[mark indices={2}] coordinates {(13.10,0.08) (13.31,0.08) (13.52,0.08)}; \node[key] at (13.70,0.08) {1-to-1, dense};
  \end{scope}
\end{tikzpicture}}
\caption{
\textbf{Long-context retrieval.} Fixed queries and relevant context with added distractors.
\textbf{(A)} Revisit PSNR.
\textbf{(B)} Query latency with RGB decoding.
\textbf{(C)} Transformer 1-to-1 and adaptive archive storage; all entries retained.
Duration is logarithmic; (B,C) also use log y-axes. OOM denotes an out-of-memory dense read.}
\label{fig:hourscale}
\end{figure}
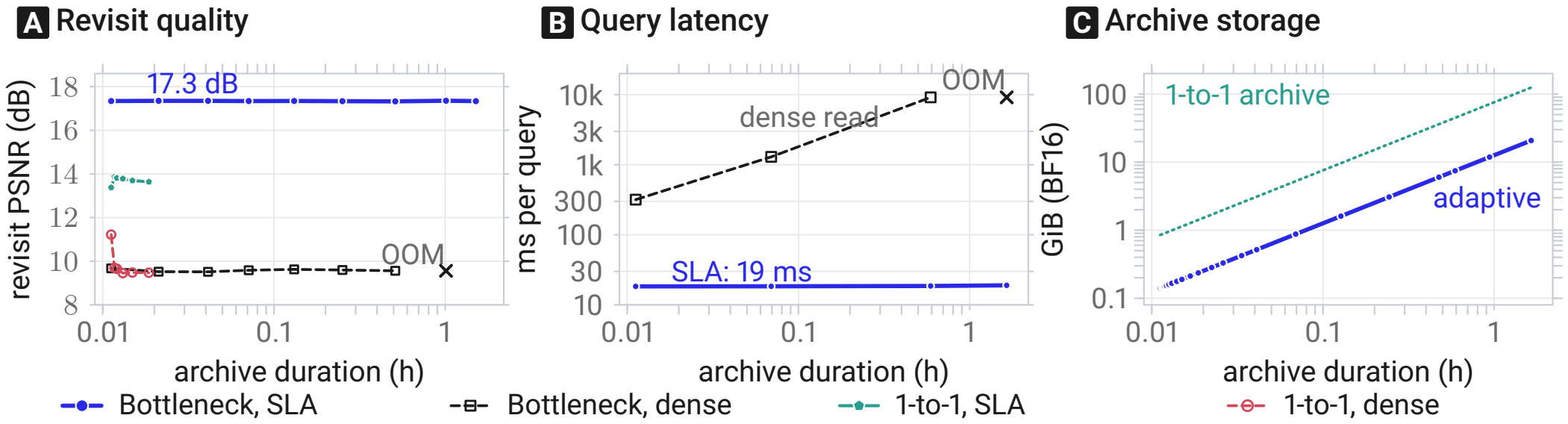

\paragraph{Robustness to irrelevant context.}
We fix the query views and relevant context, then append unrelated observations while reading 12 entries per query.
PSNR remains near 17.3\,dB as the archive grows, whereas dense reading eventually runs out of memory (Figure~\ref{fig:hourscale}A).
PSNR is lower than on DL3DV because KITTI-360 is outside the training domain and revisits occur minutes apart, with changes in shadows and scene content.
Across 384 revisits from six query drives, combining nine independent drives into archives containing 1.87--1.98 hours of observations changes PSNR by at most 0.3\,dB relative to reading only relevant observations.
Moreover, 92--100\% of selected entries come from relevant chunks (Appendix~\ref{app:kitti-retrieval}), showing that unrelated observations are rarely retrieved.

\paragraph{Runtime and storage.}
Using an optimized implementation on a single NVIDIA B200, with cached landmarks and a resident archive, retrieval and RGB decoding take about 19\,ms for archives of up to 1.65 hours (Figure~\ref{fig:hourscale}B). 
Storage grows linearly at 12.6\,GiB/hour (Figure~\ref{fig:hourscale}C), and each chunk is encoded once in about 73\,ms.

\subsection{End-to-end Video Generation}
\label{sec:exp:external}
We compare against implicit state- and cache-based systems SANA-WM~\citep{sanawm} and ReWorld; the point-cloud cache of Gen3C; and the hybrid spatial memories of Matrix-Game 3.5 and AlayaWorld.
We evaluate on \rev{seven} datasets with shared past observations and a clean starting frame, scoring only future frames.
Our video model is a pose-conditioned Wan2.2-TI2V-5B trained jointly with the memory (Section~\ref{sec:method:training}).
We report PSNR, LPIPS, observed-anchor rotation error $\Delta R_\Omega$ (VGGT-$\Omega$), \rev{and multi-view consistency measured by MEt3R~\citep{met3r}.}
While PSNR is sensitive to moving objects and lighting changes, rotation error measures agreement with the commanded rotation relative to the observed scene.

\begin{table}[t]
\centering
\caption{End-to-end comparison on \rev{seven datasets (clip counts in parentheses)}: PSNR$\uparrow$/LPIPS$\downarrow$
per dataset and averages over all seven datasets, with rotation error $\Delta R_\Omega$ ($^\circ$,
$\downarrow$)\rev{ and MEt3R$\downarrow$} (MEt3R averaged without MIND). \textbf{Bold}/\underline{underline}: best/second per group; memory-only unranked.}
\label{tab:benchmarks}
\scriptsize\setlength{\tabcolsep}{1.5pt}
\begin{tabularx}{\linewidth}{@{}l*{7}{>{\centering\arraybackslash}X}*{4}{>{\centering\arraybackslash}p{0.058\linewidth}}@{}}
\toprule
\multirow{2}{*}{Method} & \multirow{2}{*}{\shortstack{RE10K\\(24)}} & \multirow{2}{*}{\shortstack{Oxford\\Spires (48)}} & \multirow{2}{*}{\shortstack{KITTI-360\\(10)}} & \multirow{2}{*}{\shortstack{DL3DV\\(64)}} & \multirow{2}{*}{\shortstack{SpatialVID\\(15)}} & \multirow{2}{*}{\shortstack{Sekai\\(15)}} & \multirow{2}{*}{\shortstack{MIND\\(2)}} & \multicolumn{4}{c}{Average} \\
\cmidrule(lr){9-12}
 & & & & & & & & PSNR$\uparrow$ & LPIPS$\downarrow$ & $\Delta R_\Omega^\circ\!\downarrow$ & MEt3R$\downarrow$ \\
\midrule
\multicolumn{12}{@{}l}{\textit{Bidirectional window generators}} \\
Gen3C & \underline{16.57}/\underline{.372} & \underline{17.26}/.426 & 10.18/.659 & 13.78/.549 & \underline{19.02}/\underline{.255} & \underline{16.79}/\underline{.327} & 13.71/\underline{.482} & \underline{15.33} & 0.439 & 5.79 & 0.122 \\
Matrix-Game 3.5 & 15.38/.407 & 16.09/\underline{.414} & \underline{10.50}/\underline{.622} & \underline{14.10}/\underline{.445} & 17.95/.292 & 16.05/.361 & \underline{14.24}/.485 & 14.90 & \underline{0.432} & \underline{2.60} & \underline{0.116} \\
\rowcolor{expblue!8}
Ours, bidirectional & \textbf{17.30}/\textbf{.334} & \textbf{17.46}/\textbf{.339} & \textbf{15.02}/\textbf{.388} & \textbf{18.08}/\textbf{.257} & \textbf{20.27}/\textbf{.212} & \textbf{17.37}/\textbf{.271} & \textbf{14.65}/\textbf{.393} & \textbf{17.16} & \textbf{0.313} & \textbf{1.37} & \textbf{0.099} \\
\midrule
\multicolumn{12}{@{}l}{\textit{Causal / streaming autoregressive generators}} \\
ReWorld-5B & 13.72/.501 & 11.87/.631 & 8.73/.699 & 10.74/.691 & 15.73/.423 & 13.48/.520 & \underline{12.63}/\underline{.594} & 12.41 & 0.580 & 16.56 & \underline{0.107} \\
SANA-WM & 13.18/.569 & 11.94/.608 & 9.25/.717 & 10.58/.690 & 15.02/.478 & 13.39/.513 & 11.91/.640 & 12.18 & 0.602 & \underline{16.48} & 0.125 \\
AlayaWorld v1.1 & \underline{15.34}/\underline{.427} & \underline{13.31}/\underline{.563} & \underline{9.55}/\underline{.691} & \underline{12.55}/\underline{.676} & \underline{15.96}/\underline{.420} & \underline{14.89}/\underline{.448} & 12.05/.654 & \underline{13.38} & \underline{0.554} & 21.52 & 0.131 \\
\rowcolor{expblue!8}
Ours, AR & \textbf{17.07}/\textbf{.355} & \textbf{16.53}/\textbf{.397} & \textbf{13.58}/\textbf{.470} & \textbf{17.16}/\textbf{.294} & \textbf{19.48}/\textbf{.251} & \textbf{16.30}/\textbf{.338} & \textbf{13.63}/\textbf{.475} & \textbf{16.25} & \textbf{0.369} & \textbf{2.00} & \textbf{0.101} \\
\midrule
\multicolumn{12}{@{}l}{\textit{Memory-only reconstruction}} \\
Ours, memory-only & 18.81/.365 & 17.40/.523 & 16.86/.476 & 20.00/.308 & 21.87/.269 & 18.18/.430 & 16.76/.465 & 18.55 & 0.405 & 3.37 & 0.091 \\
\bottomrule
\end{tabularx}

\end{table}

\paragraph{Results.}
Both our bidirectional and autoregressive models outperform all baselines in their respective groups on every dataset in PSNR and LPIPS, and achieve the lowest mean rotation error (Table~\ref{tab:benchmarks}).
The AR model also outperforms all bidirectional baselines on average, despite generating causally\rev{, and runs in real time with memory on one B200 (Appendix~\ref{app:speed})}.
Qualitative comparisons are shown in Figures~\ref{fig:exp-generation} and \ref{fig:exp-generation-full}.

\paragraph{Generation versus regression.}
The memory-only results (last row of Table~\ref{tab:benchmarks} and second-to-last column of Figure~\ref{fig:exp-generation}) are produced by the separately trained RGB codec.
As a deterministic regressor, it achieves the highest mean PSNR but blurs uncertain content.
Bidirectional generation produces sharper outputs, improves LPIPS on every dataset, and halves the mean rotation error.

\begin{figure}[t]
\centering
\resizebox{0.94\linewidth}{!}{\input{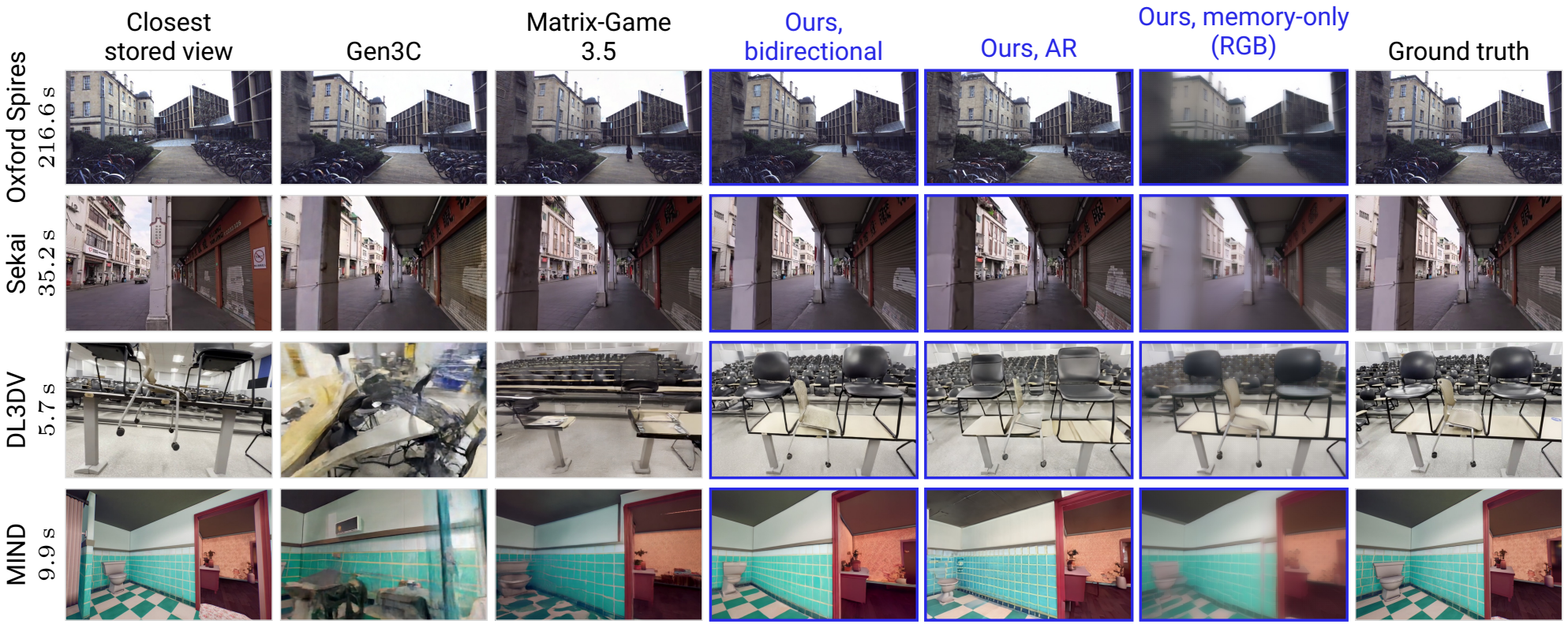}}
\caption{\textbf{Qualitative comparison.} Each row shares a future target across methods, including our bidirectional and AR generators. Memory-only uses the RGB codec. Labels give the capture-time gap from the closest stored view; retrieved views may differ. Gen3C and Matrix-Game 3.5 lose fine structures and geometric alignment.}
\vspace{-12pt}
\label{fig:exp-generation}
\end{figure}

\paragraph{Object persistence.}
\label{sec:exp:persistbench}
\emph{Can 4D Foundation Models Remember?}~\citep{persistbench} introduces
PersistBench, a targeted memory benchmark that evaluates object permanence, continuity, and appearance against $360^\circ$ references.
Following the protocol in Appendix~\ref{app:persistbench-static}, our bidirectional and autoregressive models achieve the best results on static objects: 91.77/86.25/90.28 for the bidirectional model, compared with the published best of 84.06/80.60/82.61 (Argus, Argus, and Gen3C, respectively).
Both models trail Gen3C on dynamic objects.
\FloatBarrier

\endgroup

\vspace{-4pt}
\section{Conclusion, Limitations, and Future Work}
\vspace{-4pt}
\label{sec:discussion}

We introduced a learned spatial memory for video world models that connects a growing history to a bounded generation context. Our approach stores observations as compact learned entries and uses lightweight landmarks for hierarchical retrieval, decoding only the entries relevant to the target view. Adaptive retention adjusts storage to the observed content and \crrev{a maximum allowed quality drop}, allocating fewer entries when greater compression is sufficient. Unlike explicit 3D memories, our representation and retrieval mechanism are trained end to end with the video generator, allowing the memory to specialize for generation without explicit scene reconstruction. Our results show that this combination supports consistent revisits over long histories while compressing the stored history and keeping decoder context bounded.

Our method is not without limitations. First, our formulation assumes known camera pose and time. \rev{Memory is written and read by pose, so its quality depends on pose accuracy. In our robustness experiments, perturbing the stored poses degraded generation more than corrupting the stored images, and learned selection did not compensate for wrong poses. We leave the investigation of this limitation to future work.} We view this primarily as a separation of concerns: our goal is to study long-term visual memory, while pose estimation or action-conditioned pose prediction could be learned jointly with memory and generation within the same end-to-end framework. Second, evaluating memory over long self-generated trajectories requires an autoregressive video generator that remains stable over long rollouts. Otherwise, generation drift becomes difficult to disentangle from memory errors. Reducing such drift is itself an active and important research direction in long-horizon video generation. We therefore isolate long-term memory using observed histories, while evaluating autoregressive generation at horizons where the underlying video model remains reliable.

Looking forward, Sparse Landmark Attention bounds the expensive decoding stage to a fixed number of entries, but landmark scoring still grows linearly with the archive. An interesting direction is to extend the hierarchical principle to landmark retrieval itself, using additional levels of compact indices to search increasingly long histories. Learned consolidation and update mechanisms could further merge repeated observations and revise stored state as environments change, improving storage efficiency and memory in dynamic scenes.

\clearpage
% !TEX root = ../iclr2027_conference.tex

\section*{AI Use Statement}
Large language models assisted with code development and debugging,
internal manuscript review and editing, LaTeX and figure layout, and checks
of consistency between the implementation, experimental descriptions and
reported results. The authors are responsible for verifying the
implementation, references, empirical results and final text, and take
full responsibility for the content of this submission.

\section*{Ethics Statement}
This work studies memory-conditioned video generation using existing
video datasets and synthetic data from a game engine. Improved long-term
visual memory can support simulation and interactive content creation, but
can also retain sensitive details from observed scenes and produce
misleading depictions of real places or events. Memory archives should be
treated as potentially sensitive data, with appropriate access and retention
controls. Generated videos should be identified as synthetic, and downstream
use should respect dataset licenses, privacy and consent.

\section*{Reproducibility Statement}
We will supply all evaluation code to enable independent evaluation
of all reported results. Section~\ref{sec:method} describes the memory architecture, and
Appendix~\ref{app:spa-theory} gives the sparse landmark attention analysis.
Appendices~\ref{app:benchmark} and~\ref{app:exp-protocol} document benchmark
construction, preprocessing, evaluation cohorts, metrics and model-specific
comparison settings.
Appendix~\ref{app:formulas} collects the formulas used in Section~\ref{sec:method}.
Appendix~\ref{app:data} describes architecture and implementation details,
training stages, data sampling and objectives. Appendix~\ref{app:extra-ablations} \crrev{describes and evaluates the adaptive-write
allocation rule}; Appendix~\ref{app:kitti-retrieval} reports additional
retrieval evaluations.

\section*{Acknowledgments}
We thank Matan Abudy, Yoav Harris, and Gabriel Serusi for their feedback and helpful suggestions.
This research was supported in part by Len Blavatnik and the Blavatnik family foundation.

\begingroup
\small
\bibliography{iclr2027_conference}
\bibliographystyle{iclr2027_conference}
\endgroup
\clearpage

% !TEX root = ../iclr2027_conference.tex

\appendix
\numberwithin{equation}{section}
\counterwithin{table}{section}
\counterwithin{figure}{section}

\section{Benchmark Construction}
\label{app:benchmark}

\paragraph{Relation to prior benchmarks.}
Prior benchmarks test object persistence~\citep{persistbench},
loop revisits~\citep{worldtrace}, and entity, environment, and causal
consistency~\citep{mbench}. Our
evaluation uses MIND~\citep{mind} and revisit protocols built from KITTI-360,
Oxford Spires, SpatialVID, Sekai, and
DL3DV~\citep{kitti360,oxfordspires,spatialvid,sekai,dl3dv}, including archives
up to nearly two hours; the rest of this appendix describes their construction.

\subsection{Geometry annotation and revisit mining}
We re-annotated the video data used for revisit mining with
VGGT-$\Omega$~\citep{vggtomega} to estimate camera geometry and
MoGe-2~\citep{moge2} to recover metric scale. These annotations provide the
camera geometry used by the model.

\begin{figure}[!ht]
\centering
\resizebox{\linewidth}{!}{\input{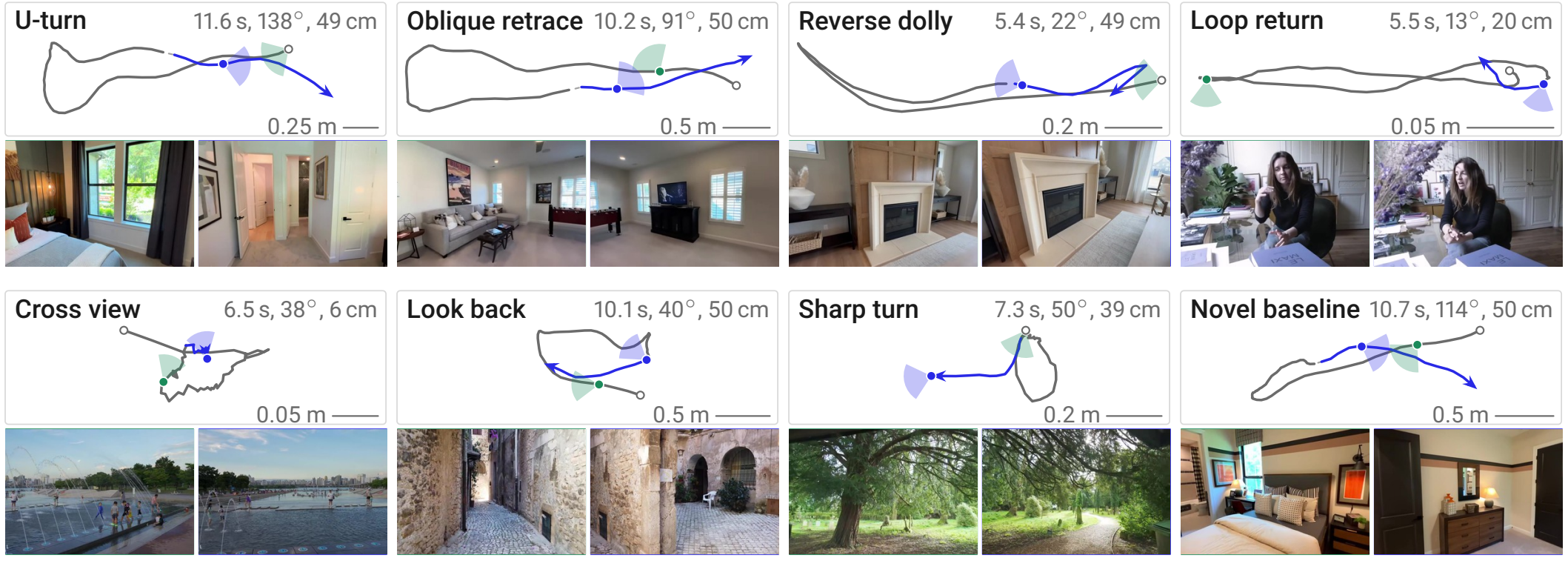}}
\caption{SpatialVID hard-case mining examples, one per scenario label.
Each panel shows an estimated top-down trajectory above a stored frame
(left) and a return frame (right). Gray and blue paths denote the stored
pass and return; green and blue wedges mark the displayed views' fields
of view. Annotations give their time separation $\Delta t$, heading
difference, and camera distance.}
\label{fig:hardmined}
\end{figure}

For mining, we used the original ViPE~\citep{vipe} annotations as a
pre-filter to identify candidate revisit types from camera trajectories.
These include U-turns, retraced paths, loop returns, and look-backs
(Figure~\ref{fig:hardmined}). The original annotations serve to find
candidates; the re-annotated geometry supplies their camera conditioning.

Each example pairs earlier observations with later, held-out views
of a previously visited scene. Memory and targets come from the same source
video, including for synthetic examples. Observation counts, temporal gaps,
and target sampling are specified for each evaluation in
Appendix~\ref{app:exp-protocol}.

\FloatBarrier
\section{Experimental Protocol and Comparison Scope}
\label{app:exp-protocol}

\subsection{Codec comparison}
\rev{The codec test set consists of 64 DL3DV-10K scenes selected by camera trajectory that were not
used for training, validation, or checkpoint selection. They were selected
deterministically after pose and video quality checks. Each scene provides 128
unique first-loop observations (96--120 in eight scenes) and 32 targets sampled
from 96 second-loop frames, excluding targets within 32 frames of memory.}
Images are resized to $512\times768$ with bilinear antialiasing. PSNR,
SSIM and LPIPS-Alex are measured over the full frame, without visibility
masks. Dense and sparse
variants are trained separately; inference-only selection baselines use the same final
RGB codec and fully retained archive.

All three encoders process eight-frame chunks. The 1-to-1 encoder stores
one 1,536-token feature grid per frame. The fixed bottleneck stores
$2\times512$ tokens per chunk, and the adaptive bottleneck supports 0--4
entries of 512 tokens each. With all entries retained, a 128-frame archive
contains 196,608, 16,384 and 32,768 tokens, respectively. A 6,144-token read
opens 4, 6 and 12 read units; the fixed bottleneck groups two entries per unit. Compression ratios count stored tokens and exclude landmarks and metadata.

Random, uniform-stride and nearest-pose controls use ordinary
attention over the selected entries. The 12-layer dense reader with learned
selection separates the effect of selection from the SLA mixture.
The dense-attention oracle ranks entries by attention mass at layers
0, 4, 8 and 11, using at most 64 query positions.
Nearest-pose selection combines translation normalized by the spatial extent of the archive with viewing-direction difference.

The separate LagerNVS baseline uses its released checkpoint
at native resolution, below our $512\times768$, and its own camera
normalization. Its nearest-pose variant chooses sources by camera position.

\subsection{Learning curves and long archives}
The learning curves evaluate 73 training checkpoints. Dense and sparse reads
use the same checkpoint at each point.

The KITTI read-budget study uses whole-drive archives. The
archive-growth study instead starts with chunks relevant to fixed queries
and appends unrelated drives, so the two studies have different dense
references. Archive growth retains four entries per chunk and reads 12
entries per query. The fused-archive evaluation uses six query drives with
64 revisits each. Its nearly two-hour duration sums nine independent
drives. Storage curves count BF16 entries and exclude index and metadata
storage.

\subsection{Timing protocol}
\label{app:timing}
Query latency, with the archive in GPU memory, includes landmark scoring, top-$K$ selection, gathering the selected entries and RGB decoding on one NVIDIA B200 at batch one,
using the final RGB codec, cached landmarks and geometry, and optimized
kernels. At $512\times768$, each point uses 24 warm-up and 40 timed
queries, giving about 19\,ms per query. Encoding one eight-frame chunk
into entries and landmarks with the same optimized kernels takes about
73\,ms. Host-to-GPU transfer, compilation, warm-up, disk I/O and video diffusion are
excluded.
\rev{The dense baseline in Figures~\ref{fig:teaser}C and~\ref{fig:hourscale}B
uses the final adaptive codec with attention over all stored entries and RGB
decoding, with the archive kept in GPU memory on the same B200 at batch one.
}

\subsection{Generation speed and memory growth}
\label{app:speed}
\rev{Table~\ref{tab:speed} reports generation speed, peak GPU memory, history growth and history cutoff on one NVIDIA B200 at batch one. Our AR speed includes writing the generated frames into the archive with the encoder (Appendix~\ref{app:timing}). For a retrieval baseline under the same generator, we simulate Context-as-Memory~\citep{contextasmemory} on our AR model: it stores RGB frames, and in each four-frame block VAE-encodes 20 retrieved frames, writes them into the KV cache, and denoises with a 28-latent context. Writing the retrieved latents into the KV cache dominates its cost (352\,ms per block) and repeats every block, whereas our generator receives one memory latent per frame.}

\begin{table}[h]
\centering
\caption{\rev{Generation speed and memory growth on one B200, batch one. Cutoff: the longest history a method can use.}}
\label{tab:speed}
\scriptsize\setlength{\tabcolsep}{3pt}
\begin{tabular}{@{}llrrrl@{}}
\toprule
Method & Resolution & FPS$\uparrow$ & Peak GPU & Growth / h & History cutoff \\
\midrule
Ours AR, memory & $512\times768$ & 28.3 & 23.5\,GiB & 14.2\,GB & none \\
Ours AR, no memory & $512\times768$ & 43.1 & 22.7\,GiB & 0 & 8 latents \\
Ours bidirectional, memory & $512\times768$ & 5.0 & 46.1\,GiB & 14.2\,GB & none \\
Ours bidirectional, no memory & $512\times768$ & 10.3 & 43.3\,GiB & 0 & 129-frame window \\
CaM-style on our AR generator, 20 frames (simulated) & $512\times768$ & 8.2 & 23.7\,GiB & 42.5\,GB & none \\
\midrule
SANA-WM~\citep{sanawm} & $704\times1280$ & 11.0 & 47\,GB & 0 & 2 cached blocks \\
ReWorld-5B~\citep{reworld} & $704\times1280$ & 6.7 & 68\,GB & 0 & 30 chunks (576 frames) \\
Matrix-Game 3.5~\citep{matrixgame35} & $704\times1280$ & 1.2 & 35\,GB & 64\,GB & none \\
AlayaWorld v1.1~\citep{alayaworld} & $544\times960$ & 0.45 & 44\,GB & 246\,GB & 191 frames \\
Gen3C~\citep{gen3c} & $704\times1280$ & 0.05--0.08 & 35\,GB & 1{,}200\,GB & none \\
Context-as-Memory~\citep{contextasmemory}$^\dagger$ & $640\times352$ & 1.60--0.97 & --- & $\approx$24\,GB & none \\
\bottomrule
\end{tabular}
\par\smallskip
\raggedright\scriptsize $^\dagger$Reported in the paper for 1--20 context frames; no public code.
\end{table}

\subsection{KV-cache storage baseline}
\label{app:kv-storage}
Figure~\ref{fig:teaser} estimates the storage required to retain
self-attention keys and values for the full history in Wan2.2-TI2V-5B~\citep{wan22}.
The model has $L=30$ layers and attention width $d=3{,}072$.
At $512\times768$ resolution, the VAE's spatial stride of 16 and
$2\times2$ DiT patches yield $n=(512/32)(768/32)=384$ tokens per
independently encoded frame. At 10 frames/s, one hour contains $F=36{,}000$
frames. Storing both keys and values in BF16 ($b=2$ bytes per element),
for one sequence and one cache per layer, requires
\begin{equation}
S_{\mathrm{KV}}=2LdnFb
=5.096\times10^{12}\ \text{bytes}
\approx5.1\ \text{TB}\;(4.63\ \text{TiB}).
\end{equation}
This is a storage estimate for framewise history encoding; it excludes
model weights, text cross-attention caches, and temporary activations.
The learned-memory storage value in the figure comes from the measured KITTI archive.

\subsection{Video-generation comparison}
\rev{Table~\ref{tab:benchmarks} uses 178 fixed clips: 24 from RealEstate10K,
48 from Oxford Spires, 10 from KITTI-360, 64 from DL3DV, 15 each from
SpatialVID and Sekai walking, and two from MIND.}
Each supplies 128 earlier observations and a ground-truth starting frame.
All methods use the same future targets and random seed. We score 128
future frames per clip, except for \rev{twelve DL3DV clips with 114--125} valid targets.
We average frames within clips, clips within datasets, and the \rev{seven} dataset
means equally. Released models retain their native resolution, how they use past observations, and sampling schedule; outputs are mapped to a
shared scoring crop per clip.

Our bidirectional model uses 50 denoising steps, jointly
producing the supplied anchor and 128 future frames. Our autoregressive
model uses four-step DMD sampling and an eight-latent context.
Both generate at $768\times512$ and express all cameras relative to the starting frame. The memory-only row uses the separately trained RGB
codec with $K=16$. Gen3C and Matrix-Game 3.5
jointly denoise windows and may extend them autoregressively; the other
group uses causal or streaming autoregressive generators.

SANA-WM~\citep{sanawm} uses its streaming release with the starting frame as attention sink and
supplied history. AlayaWorld uses its released autoregressive teacher,
initialized from the anchor, with the corresponding low-resolution
projection weights. \rev{We exclude GIM-World from this comparison because its fixed-step discrete action interface cannot faithfully represent the continuous camera trajectories across this evaluation set.}
MIND intrinsics estimated from observed RGB with VGGT-$\Omega$ are rescaled from the VGGT-$\Omega$ input resolution before adapting to each model's resolution.
No future target RGB is used for conditioning.

\paragraph{Multi-view consistency.}
\rev{We evaluate MEt3R~\citep{met3r} using MASt3R geometry, FeatUp-DINO16 features, and cosine distance. Frames are center-cropped to a square and resized to $256\times256$. We score pairs $(t,t+4)$ over the future sequence and average within clips, within datasets, and equally across datasets. Ground-truth videos score 0.095 under the same protocol. Lower MEt3R indicates greater multi-view consistency.}

\subsection{Rotation-error measurement}
Rotation error uses VGGT-$\Omega$ on four fixed target blocks of up
to 32 frames. Each estimation batch contains the query anchor, seven
pose-selected earlier observations, and the union of 32 chronological
generated views (24 in the shorter final block) and eight fixed target
views. Only the eight fixed target views are scored; the added views
provide temporal context from each method's own predictions.
Estimated and commanded orientations are compared in the query-anchor
coordinate frame, and the four block means are averaged. All methods use
the same view selection and estimator.

\section{Analysis of Sparse Landmark Attention}
\label{app:spa-theory}

SLA adapts the two-level attention and gradient path of
HiLS~\citep{hils} to a
pose-conditioned entry weighting shared across a target view. We analyze
allocation, learning, and the restriction imposed by sharing, at fixed
attention inputs.

\subsection{Entry mixture and budgeted allocation}
\label{app:spa-variational}
We use the notation of Eq.~\ref{eq:spa-read}: for $B$ eligible entries of
$P$ tokens, $S$ is a nonempty selected support, $n=(\ell,h,i)$ indexes a
layer, head, and query position, $\rho_{n,b,j}$ and $Z_{n,b}$ are the
within-entry attention weights and partition sums, $u_{n,b}$ is the
within-entry attention output, $\pi_b=\operatorname{softmax}_{b\in S}(g s_b)$
are the selected-entry mixture weights with learned scale $g$, and
$o_n=o^{(\ell)}$ is the combined output.
In the SLA layers ($\ell<4$), Eq.~\ref{eq:spa-read} gives joint attention
$P_n(b,j)=\pi_b\rho_{n,b,j}$, with zero mass outside $S$.
Each row distributes the fixed entry mass
$\pi_b$ within entry $b$. In contrast, adding $g s_b$ to token logits
before a single softmax gives entry mass proportional to
$e^{g s_b}Z_{n,b}$; it agrees with SLA only when $Z_{n,b}$ is constant
across selected entries.

\begin{proposition}[Top-$K$ allocation]
\label{prop:spa-topk}
For finite $s\in\mathbb R^B$, $g>0$, and $1\le K\le B$, softmax over
the $K$ largest scores solves
\begin{equation}
\max_{\pi\in\Delta^B,\;|\operatorname{supp}\pi|\le K}
\bigl[g\pi^\top s+H(\pi)\bigr],\qquad
H(\pi)=-\sum_b\pi_b\log\pi_b,
\label{eq:spa-variational}
\end{equation}
where $\Delta^B$ is the probability simplex and $0\log0=0$.
The solution is unique if no score tie crosses the support boundary.
\end{proposition}
\begin{proof}
On any nonempty support $A$, let $Z_A=\sum_{b\in A}e^{g s_b}$ and
$\sigma_b^A=e^{g s_b}/Z_A$. The objective is
$\log Z_A-D_{\mathrm{KL}}(\pi\Vert\sigma^A)$, maximized by
$\sigma^A$. Adding an entry increases $Z_A$; replacing a selected score
by a larger one also increases it because $g>0$. Thus a top-$K$ support
is optimal, with boundary ties the only ambiguity.
\end{proof}

\subsection{Learning the scores}
\label{app:spa-gradient}
With detached support $S$, differentiating the mixture over rows
$\mathcal N$ of layers 0--3 gives
\begin{equation}
\frac{\partial\mathcal L}{\partial s_b}
=g\pi_b\sum_{n\in\mathcal N}
\left\langle\frac{\partial\mathcal L}{\partial o_n},
u_{n,b}-o_n\right\rangle,\qquad b\in S.
\label{eq:spa-gradient-app}
\end{equation}
This follows from the softmax Jacobian and the chain rule; the gradients include later layers and temporary memory updates. A negative derivative
raises a score when shifting mass toward that entry locally reduces loss.
Unselected scores receive no direct mixture gradient, but archive-wide
normalization of content compatibility can train unselected landmarks;
exploration swaps train their tokens. At $|S|=1$ the mixture gradient
vanishes. Parameters shared with entry construction also receive
gradients through paths outside Eq.~\ref{eq:spa-gradient-app}.

\subsection{Omitted entries and shared weighting}
\label{app:spa-sharing}
At the same inputs, dense attention has entry marginal
$\alpha_{n,b}=Z_{n,b}/\sum_{b'}Z_{n,b'}$. Hard omission makes its KL
to SLA infinite, so define omitted mass $1-M_n(S)$ separately, where
$M_n(S)=\sum_{b\in S}\alpha_{n,b}$.
On $S$, write $\alpha_{n,b}^S=\alpha_{n,b}/M_n(S)$ and
$P_n^{\mathrm{dense},S}(b,j)=\alpha_{n,b}^S\rho_{n,b,j}$.
The common within-entry conditionals cancel:
$D_{\mathrm{KL}}(P_n^{\mathrm{dense},S}\Vert P_n)
=D_{\mathrm{KL}}(\alpha_n^S\Vert\pi)$.

\begin{proposition}[Best shared weighting]
\label{prop:spa-barycenter}
For $w_n\ge0$, $\sum_n w_n=1$, define
$\bar\alpha^S=\sum_n w_n\alpha_n^S$. Every distribution $\pi$ positive on $S$ satisfies
\begin{equation}
\sum_n w_nD_{\mathrm{KL}}(\alpha_n^S\Vert\pi)
=\sum_n w_nD_{\mathrm{KL}}(\alpha_n^S\Vert\bar\alpha^S)
+D_{\mathrm{KL}}(\bar\alpha^S\Vert\pi).
\label{eq:spa-barycenter}
\end{equation}
The minimizer is $\bar\alpha^S$; the minimum is $I(N;J)$ under
$P(N=n,J=b)=w_n\alpha_{n,b}^S$.
\end{proposition}
\begin{proof}
Split $\log(\alpha_{n,b}^S/\pi_b)$ into
$\log(\alpha_{n,b}^S/\bar\alpha_b^S)+\log(\bar\alpha_b^S/\pi_b)$
and sum. The second term is nonnegative and vanishes at
$\pi=\bar\alpha^S$; the first is the stated mutual information.
\end{proof}

\section{Method Formulas}
\label{app:formulas}

This appendix collects the formulas referenced in Section~\ref{sec:method},
in the order in which the Method uses them. Implementation settings
are in Appendix~\ref{app:data}.

\paragraph{Writer attention mask (Section~\ref{sec:method:encoder}).}
Frame tokens attend within their chunk; the current registers additionally
read the cached key--value states of the retained entries of the preceding
chunks. For retained prefix length $\kappa(a)$ at chunk age $a$, the
entry-level mask is
\begin{equation}
\mathcal A\bigl((c,p)\leftarrow(c',p')\bigr)
=\mathbf1\!\left[c'=c\ \lor\
\bigl(0<c-c'<16\ \land\ p'<\kappa(c-c')\bigr)\right].
\label{eq:mixer-mask}
\end{equation}

\paragraph{Landmark summaries and entropies (Section~\ref{sec:method:encoder}).}
Let $P=hw$ and $R_{c,p}=\{r_{c,p,j}\}_{j=1}^{P}$ denote the entry's tokens.
Each head $h$ uses a learned query $q_{p,h}$, shared across chunks at entry
position $p$, and projected keys $k_{c,p,j,h}=W_h^Kr_{c,p,j}$ with learned
$W_h^K\in\mathbb R^{d\times D}$; bars denote PRoPE transforms using the
entry's pose. The pooling weights and summary are
\begin{equation}
a_{c,p,j,h}=\operatorname{softmax}_{j}\!\left(
\bar q_{c,p,h}^{\top}\bar k_{c,p,j,h}/\sqrt d\right),\qquad
m_{c,p,h}=\sum_{j=1}^{P}a_{c,p,j,h}\bar k_{c,p,j,h},
\label{eq:landmark-pooling}
\end{equation}
and the head entropy, stored without a positional transform, is
\begin{equation}
e_{c,p,h}=-\sum_{j=1}^{P}a_{c,p,j,h}\log a_{c,p,j,h}.
\label{eq:landmark-entropy}
\end{equation}

\paragraph{Landmark scoring (Section~\ref{sec:method:read}).}
Let $\mathcal E$ be the retained entries. For an entry $b=(c,p)$, write
$m_{b,u}=m_{c,p,u}$, $e_{b,u}=e_{c,p,u}$, and $\mathrm{pos}(b)=p$; the
landmark heads $u$ number $H_{\mathrm L}=H$ with width $d_{\mathrm L}=d$.
The target view is represented by $A$ camera rays with directions
$d_{t,a}$. For ray $a$ and head $u$, the pose-aware query is
\begin{equation}
\bar q_{t,a,u}=\mathcal T_{t,a}\bigl([\zeta+W_f d_{t,a}]_u\bigr),
\label{eq:landmark-query}
\end{equation}
where $\mathcal T_{t,a}$ applies PRoPE with the target pose, $\zeta$ is
learned, and $W_f$ is zero-initialized. The landmark-attention weights and
content compatibility are
\begin{equation}
\omega_{t,b}^{a,u}=\operatorname{softmax}_{b\in\mathcal E}
\left(\frac{\bar q_{t,a,u}^{\top}m_{b,u}}{\sqrt{d_{\mathrm L}}}+e_{b,u}\right),
\qquad C_{t,b}=\log\left(\frac1{AH_{\mathrm L}}\sum_{a,u}\omega_{t,b}^{a,u}\right).
\label{eq:spa-content}
\end{equation}
For a fixed target, write $C_b=C_{t,b}$. The relevance score combines $C_b$
with explicit geometric and temporal features,
\begin{equation}
s_b=\gamma_g\hat d_b+\beta_{\mathrm{pos}(b)}
+f_\theta(\mathbf f_b)+\gamma_cC_b,\qquad
\mathbf f_b=\left[\widetilde d_b,\log\widetilde d_b,\cos\phi_b,\phi_b,
\frac{U_t^\top(c_b-c_t)}{\|c_b-c_t\|_2},\widetilde a_b\right],
\label{eq:spa-score}
\end{equation}
where $\hat d_b$ is the standardized negative camera distance,
$\widetilde d_b$ the distance relative to the median entry distance,
$\phi_b$ the forward-axis disagreement, $\widetilde a_b$ the chunk index
linearly normalized to $[0,1]$ over the archive (zero for a single chunk),
$U_t$ the target camera-to-world rotation, and $c_t,c_b$ the camera centers;
$f_\theta$ is the learned scoring network and $\gamma_g$, $\gamma_c$ and the
per-position bias $\beta$ its scalar coefficients.

\paragraph{Selection and decoding (Section~\ref{sec:method:read}).}
The reader selects $S=\operatorname{TopK'}(s)$ with $K'=\min(K,|\mathcal E|)$,
once per target, with non-differentiable indices and differentiable scores, and forms the
selected-entry mixture weights $\pi_b=\operatorname{softmax}_{b\in S}(g\,s_b)$
with a learned scale $g$ initialized to $0.1$. In the context decoder,
let $n=(\ell,h,i)$ index a layer, head, and target-token position. For
decoder head width $d_{\mathrm D}$, let $z_{n,b,j}=q_n^\top k_{n,b,j}/\sqrt{d_{\mathrm D}}$
be the token logits (including positional transforms),
$Z_{n,b}=\sum_j e^{z_{n,b,j}}$, $\rho_{n,b,j}=e^{z_{n,b,j}}/Z_{n,b}$ the
within-entry attention weights, and $u_{n,b}=\sum_j\rho_{n,b,j}v_{n,b,j}$.
Writing $u_b^{(\ell)}=u_{n,b}$ and $Z_b^{(\ell)}=Z_{n,b}$ for a fixed head
and target token, the decoder combines the selected entries as
\begin{equation}
o^{(\ell)}=\sum_{b\in S}w_b^{(\ell)}u_b^{(\ell)},\qquad
w_b^{(\ell)}=\begin{cases}
\pi_b, & 0\le\ell<4,\\[2pt]
\displaystyle\frac{Z_b^{(\ell)}}{\sum_{c\in S}Z_c^{(\ell)}}, & 4\le\ell<12,
\end{cases}
\label{eq:spa-read}
\end{equation}
with $o_n=o^{(\ell)}$. The first four layers share $\pi_b$ across layers,
heads, and target positions; the remaining eight use ordinary attention over
the same entries.

\paragraph{Codec reconstruction loss (Section~\ref{sec:method:training}).}
The RGB codec trains its writer, reader, and image head with unit-weighted
image MSE and frozen VGG19 perceptual losses on the held-out target $I_t$:
\begin{equation}
\mathcal L_{\mathrm{codec}}=
\|\widehat I_t-I_t\|_2^2+
\mathcal L_{\mathrm{VGG19}}(\widehat I_t,I_t).
\label{eq:codec-loss}
\end{equation}

\paragraph{VAE-latent refinement loss (Section~\ref{sec:method:training}).}
With the latent head predicting $\widehat z_t^{\mathrm{mem}}$ in the frozen
VAE space, the refinement objective is
\begin{equation}
\mathcal L_{\mathrm{latent}}=\mathcal L_1^{\mathrm{latent}}
+0.25\,\mathcal L_{\mathrm{Charbonnier}}^{\mathrm{image}}
+0.50\,\mathcal L_{\mathrm{VGG19}}^{\mathrm{image}}
+0.05\,\mathcal L_{\mathrm{gradient}}^{\mathrm{image}},
\label{eq:latent-loss}
\end{equation}
where the image terms are computed on targets decoded through the frozen VAE
decoder; Appendix~\ref{app:latent-alignment} defines each term.

\paragraph{Flow-matching loss (Section~\ref{sec:method:training}).}
For $z_0\sim\mathcal N(0,I)$, target latent $z_1$, and
$z_s=(1-s)z_0+sz_1$, the joint codec--DiT stage minimizes
\begin{equation}
\mathcal L_{\mathrm{flow}}=\mathbb E_{s,z_0,z_1}
\left\|v_\psi(z_s,s\mid y_t,a_t,\widehat z_t^{\mathrm{mem}})-(z_1-z_0)\right\|_2^2,
\label{eq:flow-loss}
\end{equation}
conditioned on recent context $y_t$, control $a_t$, and the predicted
memory latents $\widehat z_t^{\mathrm{mem}}$.

\paragraph{Adaptive retention rule (Sections~\ref{sec:method:encoder} and~\ref{sec:method:training}).}
\crrev{The allocation head predicts the self-reconstruction loss of each
entry; each chunk keeps the shortest prefix whose dropped entries stay within
the allowed quality drop $\varepsilon$ (Equation~\ref{eq:write-target},
Appendix~\ref{app:write-policy}).}

\section{Implementation and Training Details}
\label{app:data}

Table~\ref{tab:training-stages} summarizes the training stages and
branches.

\paragraph{Encoder configuration and causal state.}
\label{app:implementation}
Table~\ref{tab:implementation-config} collects the configuration.
Frame tokens attend within their chunk; current registers read historical
K/V without updating those states, under the mask of Eq.~\ref{eq:mixer-mask}.

\begin{table}[h]
\centering
{\small
\begin{tabularx}{\linewidth}{@{}lX@{}}
\toprule
Component & Configuration \\
\midrule
Input and entries & $512\times768$ images; 8 frames/chunk; 4 entries of
$16\times32$ tokens, width 768 \\
Camera injection & Register frame assignments $(3,7,1,5)$;
encoder layers $(1,5,11,17,23)$ \\
Writer attention & Current chunk + 15 preceding chunks; retained prefixes \\
Positional features & Head width 64: temporal/projective/horizontal/vertical
$=16/24/12/12$; rotary base $10{,}000$ \\
Landmarks and queries & $768\to64$ projection; $H_{\mathrm L}=4$ heads of width
$d_{\mathrm L}=16$; $A=5$ rays (center and corners) \\
Read budgets & Training: $K=16/8/8$ for 128/64/32 frames;
codec comparisons: $K=12$ (6,144 tokens);
video comparisons: $K=16$ (8,192 tokens) \\
Reader and exploration & Layers 0--3: SLA; 4--11: ordinary attention;
one-entry exploration swap with probability $0.1$ \\
Precision & Entries/features: BF16; camera transforms, relative geometry,
and landmark scores: FP32 \\
\bottomrule
\end{tabularx}}
\caption{Encoder and reader settings.}
\label{tab:implementation-config}
\end{table}
\FloatBarrier

\paragraph{Context-decoder target-token initialization.}
\label{app:decoder-init}
The decoder starts each target patch from a shared learned query token,
initialized from $\mathcal N(0,0.02^2)$. A learned linear projection of the
patch's camera-frame unit ray direction is added before target-token
normalization; its weights and bias are initialized to zero. Target pose
and patch geometry enter attention through PRoPE, and observation time
through temporal RoPE.

\paragraph{Landmark construction and selection.}
\label{app:routing}
A learned pooling query, one per entry position, constructs each landmark
using Eq.~\ref{eq:landmark-pooling}. The barred query and keys use their
respective PRoPE transforms from the entry's camera geometry. The entropy of Eq.~\ref{eq:landmark-entropy} has no
positional transform. With $H=4$ heads of width $d=16$, each landmark
contains 68 summary and entropy values, in addition to camera and time
metadata.

Landmark construction is independent of the target query. Timestamps accompany entries for
temporal RoPE in the geometry encoder and context decoder, but do not directly enter landmark
pooling or content scoring.

During
exploration, one selected entry is replaced by a sampled retained unselected entry, if available.

\paragraph{Generator interface.}
\label{app:generator}
The latent head predicts $\widehat z_t^{\mathrm{mem}}$ in the fixed
VAE space for each target latent timestep, using its pose and time.
The DiT's shared patch embedding converts these predictions to tokens,
concatenated with video tokens along the sequence dimension. Memory tokens
share the corresponding video's timestep embedding and temporal RoPE
position, with spatial offset $(\Delta\tau,\Delta h,\Delta w)=(0,64,64)$.
The bidirectional memory-conditioned stage uses a noncausal DiT;
autoregressive extensions use causal attention. In the memory-conditioned Wan stage
(Table~\ref{tab:training-stages}), the flow loss of Eq.~\ref{eq:flow-loss}
jointly trains the DiT and memory codec, including the writer, scorer,
reader, and latent head, through the predicted context.

\paragraph{Pose-conditioned Wan.}
All generator stages use Wan2.2-TI2V-5B~\citep{wan22} with its VAE and
text encoder frozen. Camera poses enter the DiT through Pl\"ucker-ray features
combined with UCPE relative-ray encoding~\citep{ucpe}. Before memory
integration, the DiT is trained for camera control without external memory;
the memory-conditioned stage continues from this model and trains the codec
and DiT jointly.

\paragraph{Autoregressive training.}
We train the autoregressive generator using a method in the style of
Self-Forcing++~\citep{selfforcingpp}.

\begin{table}[!ht]
\centering
{\small
\setlength{\tabcolsep}{4pt}
\renewcommand{\arraystretch}{1.0}
\begin{tabularx}{\linewidth}{@{}>{\raggedright\arraybackslash}p{3.3cm}
>{\centering\arraybackslash}p{2.7cm}>{\raggedright\arraybackslash}X@{}}
\toprule
Stage & Context $\to$ targets & Training description \\
\midrule
\textbf{Dense memory warm-up}
& $32\to8$
& Warm up memory writer and context decoder for scene reconstruction from memory with dense
reads and RGB/perceptual losses. \\
\addlinespace[2pt]
\textbf{Dense long-context training}
& $128\to32$
& Train long-context scene reconstruction with dense memory reads. \\
\addlinespace[2pt]
\textbf{Sparse RGB refinement}
& $32/64/128\to32$
& Train long-context reconstruction with SLA, nested dropout and diverse revisits;
four SLA layers, then eight ordinary-attention layers. \\
\addlinespace[2pt]
\leavevmode\textbf{Allocation-head training}
& $32/64/128$ context
& \leavevmode \crrev{Predict each entry's self-reconstruction loss from the stored archive, so the prefix is chosen without rendering each candidate.} \\
\addlinespace[2pt]
\textbf{VAE-latent refinement}
& $32/64/128\to32$
& Predict Wan latents with latent/image losses and SLA/nested dropout;
keep the target VAE frozen. \\
\addlinespace[2pt]
\textbf{Pose-conditioned Wan}
& Variable length
& Train camera-pose control on video clips without external memory. \\
\addlinespace[2pt]
\textbf{Memory-conditioned Wan}
& $128\to65$
& Jointly train the codec and DiT with flow matching, using retrieved
latent tokens as context. \\
\addlinespace[2pt]
\textbf{Autoregressive extension}
& $128\to128$
& Generate causally, using stored observations as context throughout
the continuation. \\
\bottomrule
\end{tabularx}}

\caption{Training stages. Context and target counts are RGB frames
at $512\times768$ (H$\times$W).}
\label{tab:training-stages}
\end{table}
\FloatBarrier

\paragraph{RGB codec objective and sampling.}
The RGB-output codec jointly trains its writer and reader with
Eq.~\ref{eq:codec-loss}, using unit weights for image MSE and frozen VGG19
perceptual loss.
The data mixture is listed in Table~\ref{tab:training-mixture}.
Real sources include SpatialVID, Sekai, and DL3DV
\citep{spatialvid,sekai,dl3dv}; synthetic data from a game engine provide
revisit pairs, using one source video per example.

\begin{table}[ht]
\centering
\caption{Codec sampling mixture.}
\label{tab:training-mixture}
\small
\begin{tabular}{lrr}
\toprule
Sample type & Conditioning frames & Weight \\
\midrule
Regular real & 128 / 64 / 32 & 5\% / 15\% / 15\% \\
Distant real & 128 / 64 / 32 & 2.5\% / 3.75\% / 3.75\% \\
Hard real & 128 & 20\% \\
Real controls & 128 & 5\% \\
Game-engine synthetic & 128 & 30\% \\
\bottomrule
\end{tabular}
\end{table}

For ordinary, distant, and control examples, retention is dense with probability
0.25 and otherwise uses nested dropout. The retention budgets
are 30/15/8 entries for 128/64/32 conditioning frames. The hard-real and
same-video synthetic examples keep all 64 entries in their 128-frame archive. Retrieval
then uses $K=16/8/8$ according to context length, independently of how many entries are stored. All conditioning chunks are encoded; retained prefixes constrain
what later encoding and reading may access. True observation times are
preserved under irregular frame sampling.

\paragraph{VAE-latent refinement before memory-conditioned generation.}
\label{app:latent-alignment}
The VAE-latent stage keeps the four-entry writer and 4+8 reader and
changes the output head and losses. Starting from the RGB-pretrained
codec, we fine-tune its writer, reader, and latent head together.
Each target is independently encoded
with the frozen Wan2.2 framewise VAE, using posterior-mean latents as targets. The context decoder grid at
$H_{\mathrm{img}}/8\times W_{\mathrm{img}}/8\times768$ is grouped into $2\times2$ cells and projected
to a frame latent at $H_{\mathrm{img}}/16\times W_{\mathrm{img}}/16\times48$. Here $H_{\mathrm{img}}$ and $W_{\mathrm{img}}$ denote image height and width. This is framewise encoding,
not temporal VAE compression. A linear skip and a small local residual branch
predict the latent. Its training objective is Eq.~\ref{eq:latent-loss}.
Latent L1 uses all 32 targets; image losses use two sampled targets decoded
differentiably through the frozen VAE in FP32 and resized to 256$\times$384.
The Charbonnier penalty is $\sqrt{x^2+\epsilon^2}-\epsilon$ with
$\epsilon=10^{-3}$. The gradient term applies this penalty to differences
between predicted and target horizontal and vertical image gradients,
computed by adjacent-pixel finite differences, and averages the two directions.
These decoded-image losses supervise detail that latent L1 alone may not
preserve. The VAE weights remain fixed while gradients pass through its
decoder to the codec.

\FloatBarrier
\section{\crrev{Adaptive Writes: Allowed Quality Drop}}
\label{app:extra-ablations}

\crrev{Adaptive writes keep, for each chunk, the shortest prefix of entries whose
predicted loss stays within a maximum allowed quality drop $\varepsilon$.}

\subsection{\crrev{Allocation rule}}
\label{app:write-policy}
\crrev{For chunk $c$ and nested entry $p\in\{0,\ldots,3\}$, the allocation head
predicts $\widehat\Delta_{c,p}$, the PSNR the chunk's own frames lose when entry
$p$ is removed from a prefix that already excludes entries $p+1,\ldots,3$. Each
chunk keeps the shortest prefix whose dropped entries stay within $\varepsilon$:}
\begin{equation}
L_c^{\varepsilon}=\min\Big\{L\ge L_{\min}(c):\ \textstyle\sum_{p=L'}^{3}\widehat\Delta_{c,p}\le\varepsilon\ \ \text{for all } L'\ge L\Big\},
\label{eq:write-target}
\end{equation}
\crrev{with $L_{\min}(0)=1$ and $L_{\min}(c)=0$ otherwise. The head reads the archive
written at full storage; the retained prefixes are then applied causally, so later chunks are encoded against the retained prefixes. Since an entry's loss depends on how much of the archive is kept, the
head predicts it with the other chunks at 4, 2 or 1 entries, and the rule uses the
level matching the resulting average storage.}

\paragraph{Training.}
\crrev{With the codec frozen, labels are the measured per-entry
self-reconstruction losses on 12{,}000 training windows of 128 frames
(5{,}000 DL3DV, 7{,}000 SpatialVID); no evaluation video is used. The head is a
15M-parameter transformer over entries (width 384, depth 4) reading pooled stored
tokens, per-entry camera and read statistics, and a relative-pose attention bias,
trained for 8{,}000 updates. It renders nothing at inference.}

\subsection{Evaluation protocol}
\label{app:write-eval}
\rev{We evaluate on 48 held-out clips that no training stage or checkpoint
selection used: 24 RealEstate10K test clips and 24 Oxford Spires clips. Each has
128 observed frames (16 chunks of four candidate entries, 64 entries at full
storage) and 128 future frames. 
We sweep the quality drop from 0.1
to 1.5\,dB. Measured loss is the PSNR with the full archive
minus the PSNR with the retained archive, over the 128 future frames. Entries per
chunk include the first chunk, and compression is four divided by this count. As a
reference, uniform retention keeps the same number of entries in every chunk and
is compared at equal average storage.}

\begin{figure}[!tbp]
\centering
\includegraphics[width=\linewidth]{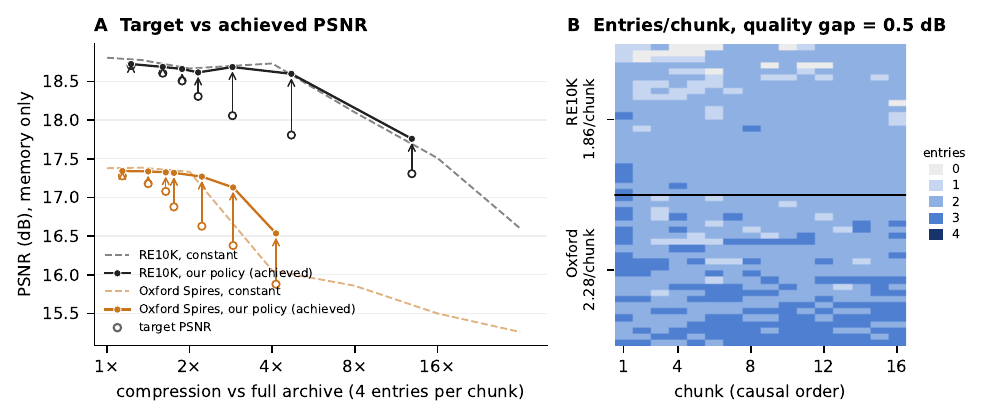}
\caption{\rev{Allocation under an allowed quality drop on held-out clips, memory-only
reconstruction: RealEstate10K (black, 24 clips) and Oxford Spires (orange, 24
clips). \textbf{(A)} Target PSNR and achieved PSNR at the selected compression; arrows connect each
pair. Dashed lines show constant (uniform) retention.
\textbf{(B)} Entries kept per chunk at an allowed drop of 0.5\,dB, with clips sorted by
average allocation within each dataset.}}
\label{fig:frontier}
\vspace{12pt}
\includegraphics[width=\linewidth]{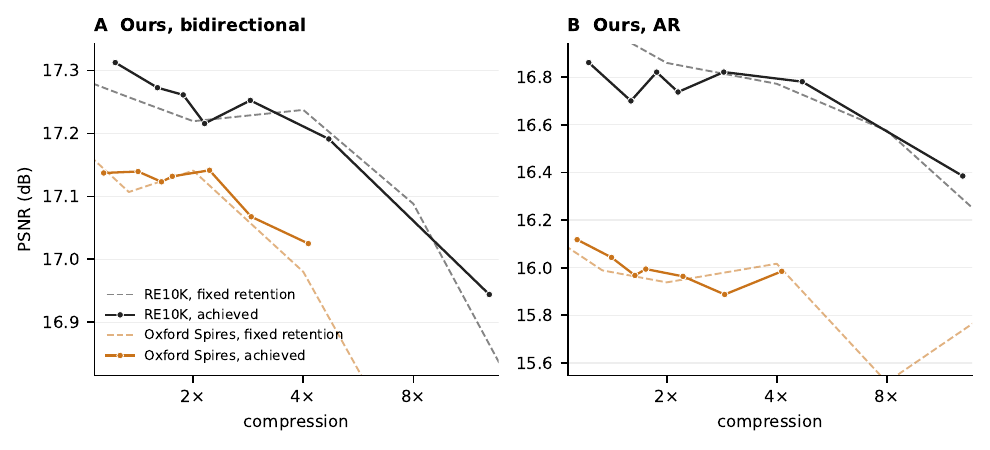}
\caption{\rev{The same retention decisions in the video generators:
achieved PSNR under our allocation rule (solid) and under fixed retention (dashed)
for the bidirectional \textbf{(A)} and autoregressive \textbf{(B)} models on the
held-out RealEstate10K and Oxford Spires clips.}}
\label{fig:qc-ratio}
\end{figure}

\paragraph{Results.}
\rev{Mean measured loss stays below the allowed drop at every setting on both
datasets (Figure~\ref{fig:frontier}A). With a 0.5\,dB allowed drop, Oxford Spires
keeps 2.28 entries per chunk and RealEstate10K 1.86, with losses of 0.06 and
0.19\,dB; 22 and 21 of 24 clips stay within the allowed drop. With a 1\,dB allowed
drop, compression reaches $2.9\times$ on Oxford Spires and $4.7\times$ on
RealEstate10K. For allowed drops up to 1\,dB, the harder Oxford Spires clips keep
1.1--1.6$\times$ more entries than RealEstate10K (Figure~\ref{fig:frontier}B). At
equal storage, quality matches uniform retention for allowed drops up to 0.5\,dB.
The same decisions transfer to the generators (Figure~\ref{fig:qc-ratio}): for
allowed drops up to 1\,dB, the bidirectional model loses at most 0.11\,dB and the
AR model at most 0.23\,dB on Oxford Spires.}

\FloatBarrier
\section{Additional Retrieval Results}
\label{app:kitti-retrieval}

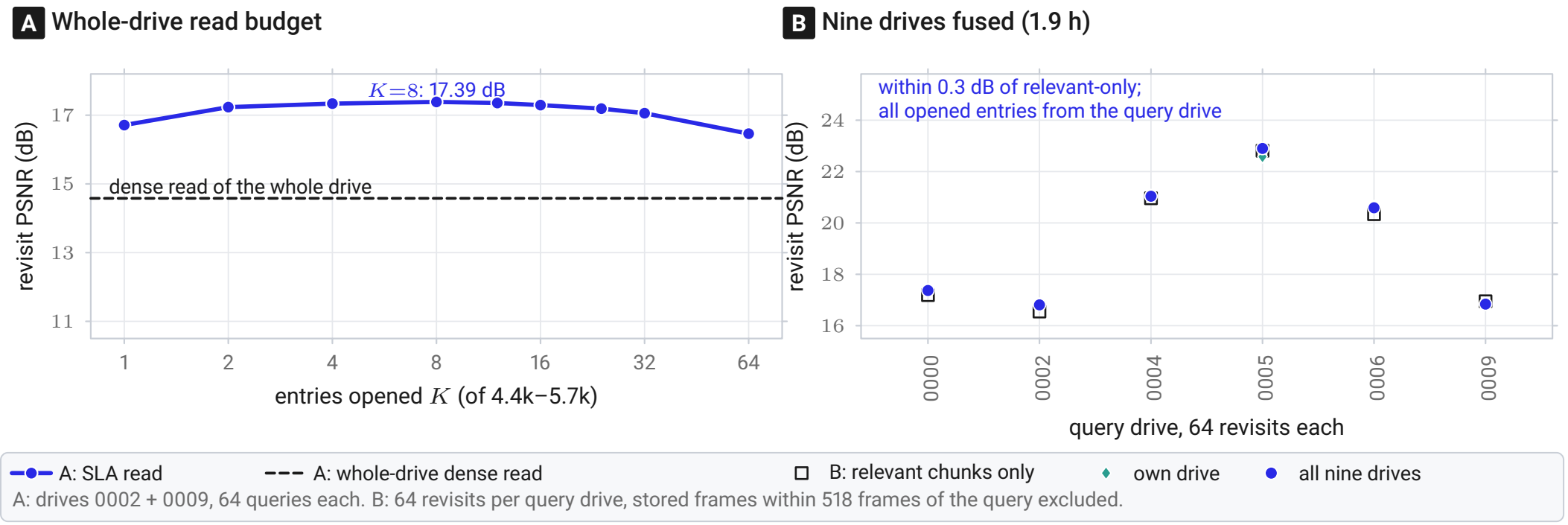
\begin{figure}[!ht]
\centering
\resizebox{\linewidth}{!}{\providecommand{\fsA}{}\providecommand{\fsC}{}\providecommand{\fsD}{}\providecommand{\fsH}{}%
\renewcommand{\fsA}{\fontsize{7.2}{8.6}\selectfont}\renewcommand{\fsC}{\fontsize{6.9}{8.3}\selectfont}%
\renewcommand{\fsD}{\fontsize{6.2}{7.4}\selectfont}\renewcommand{\fsH}{\fontsize{7.6}{9.1}\selectfont}%
\providecommand{\tf}{}\ifdefined\roboto\renewcommand{\tf}{\roboto}\else\renewcommand{\tf}{\sffamily}\fi%
\providecommand{\tfm}{}\renewcommand{\tfm}{\tf\fontseries{sb}\selectfont}%
\pgfplotsset{compat=1.18}%
\begin{tikzpicture}[x=1cm,y=1cm,font=\tf\fsA,line cap=round,line join=round]
  \definecolor{ink}{HTML}{1A1A1A}\definecolor{g2}{HTML}{6B6B6B}\definecolor{g3}{HTML}{A3A3A3}
  \definecolor{g4}{HTML}{D9D9D9}\definecolor{g5}{HTML}{EEEEEE}\definecolor{acc}{HTML}{2929E6}\definecolor{accl}{HTML}{D6DDF9}
  \definecolor{frame}{HTML}{C9CED6}\definecolor{gridc}{HTML}{E6E8EC}\definecolor{keybg}{HTML}{F7F8FA}
  \definecolor{pur}{HTML}{7E63B8}\definecolor{org}{HTML}{C9731A}\definecolor{tea}{HTML}{2A9D8F}\definecolor{ros}{HTML}{D1495B}
  \tikzset{
    tag/.style={fill=ink,text=white,font=\tf\bfseries\fsA,inner sep=0pt,minimum size=3.5mm,rounded corners=.9pt,anchor=west},
    head/.style={font=\tfm\fsH,text=ink,anchor=west,inner sep=0pt},
    lbl/.style={font=\tf\fsC,text=ink,inner sep=0pt},
    sub/.style={font=\tf\fsD,text=g2,inner sep=0pt},
    key/.style={font=\tf\fsD,text=ink,inner sep=0pt,anchor=west},
    keyframe/.style={draw=frame,fill=keybg,rounded corners=2.2pt,line width=.45pt},
    thumb/.style={inner sep=0pt,outer sep=0pt,draw=g4,line width=.4pt,anchor=south west},
    ours/.style={draw=acc,line width=1.3pt,mark=*,mark size=1.9pt,mark options={fill=acc,draw=white,line width=.5pt,solid}},
    oursd/.style={draw=acc,line width=1.0pt,dash pattern=on 2.6pt off 1.6pt,mark=o,mark size=1.8pt,mark options={draw=acc,line width=.7pt,fill=white,solid}},
    inks/.style={draw=ink,line width=.95pt,mark=square*,mark size=1.55pt,mark options={fill=ink,draw=white,line width=.45pt,solid}},
    inkd/.style={draw=ink,line width=.85pt,dash pattern=on 2.6pt off 1.6pt,mark=square,mark size=1.5pt,mark options={draw=ink,fill=white,line width=.65pt,solid}},
    pur/.style={draw=pur,line width=.95pt,mark=diamond*,mark size=2.1pt,mark options={fill=pur,draw=white,line width=.45pt,solid}},
    purd/.style={draw=pur,line width=.85pt,dash pattern=on 2.6pt off 1.6pt,mark=diamond,mark size=2.0pt,mark options={draw=pur,fill=white,line width=.65pt,solid}},
    org/.style={draw=org,line width=.95pt,mark=triangle*,mark size=1.9pt,mark options={fill=org,draw=white,line width=.45pt,solid}},
    orgd/.style={draw=org,line width=.85pt,dash pattern=on 2.6pt off 1.6pt,mark=triangle,mark size=1.85pt,mark options={draw=org,fill=white,line width=.65pt,solid}},
    tea/.style={draw=tea,line width=.95pt,mark=pentagon*,mark size=1.9pt,mark options={fill=tea,draw=white,line width=.45pt,solid}},
    tead/.style={draw=tea,line width=.85pt,dash pattern=on 2.6pt off 1.6pt,mark=pentagon,mark size=1.85pt,mark options={draw=tea,fill=white,line width=.65pt,solid}},
    ros/.style={draw=ros,line width=.95pt,mark=*,mark size=1.7pt,mark options={fill=ros,draw=white,line width=.45pt,solid}},
    rosd/.style={draw=ros,line width=.85pt,dash pattern=on 2.6pt off 1.6pt,mark=o,mark size=1.65pt,mark options={draw=ros,fill=white,line width=.65pt,solid}},
    gtwo/.style={pur},gtwod/.style={purd},gthree/.style={org},gthreed/.style={orgd},
    oom/.style={only marks,mark=x,mark size=2.4pt,mark options={line width=.9pt}},
  }
  \pgfplotsset{
    panel/.style={width=3.15cm,height=2.85cm,scale only axis=true,axis lines=box,axis line style={draw=frame,line width=.5pt},
      axis background/.style={fill=white},
      tick style={draw=frame,line width=.5pt},tick align=outside,major tick length=1.5pt,
      ticklabel style={font=\tf\fsD,text=g2},label style={font=\tf\fsC,text=ink},
      xlabel style={yshift=2pt},ylabel style={yshift=-3pt},
      grid=major,grid style={draw=gridc,line width=.4pt},clip=false,every axis plot/.append style={line cap=round},
      error bars/error bar style={line width=.55pt},error bars/error mark options={rotate=90,mark size=.8pt,line width=.55pt}},
  }
  \node[tag] at (0.00,4.35) {A}; \node[head] at (0.42,4.35) {Whole-drive read budget};
  \begin{axis}[panel,width=7.45cm,at={(0.85cm,.95cm)},xmode=log,log basis x=2,xmin=.8,xmax=80,xtick={1,2,4,8,16,32,64},xticklabels={1,2,4,8,16,32,64},
      ymin=10.5,ymax=18.2,ytick={11,13,15,17},minor tick num=0,
      xlabel={entries opened $K$ (of 4.4k--5.7k)},ylabel={revisit PSNR (dB)}]
    \addplot[inkd,mark=none] coordinates {(.8,14.581) (80,14.581)};
    \addplot[ours] coordinates {(1,16.712) (2,17.235) (4,17.337) (8,17.386) (12,17.355) (16,17.294) (24,17.191) (32,17.058) (64,16.462)};
    \node[sub,anchor=south west,text=ink] at (axis cs:.9,14.70) {dense read of the whole drive};
    \node[sub,anchor=south,text=acc] at (axis cs:8,17.51) {$K{=}8$: 17.39 dB};
  \end{axis}
  \node[tag] at (8.30,4.35) {B}; \node[head] at (8.72,4.35) {Nine drives fused (1.9 h)};
  \begin{axis}[panel,width=7.45cm,at={(9.15cm,.95cm)},xmin=.4,xmax=6.6,xtick={1,2,3,4,5,6},xticklabels={0000,0002,0004,0005,0006,0009},
      xticklabel style={font=\tf\fsD,text=g2,rotate=90,anchor=east,yshift=-1pt},ymin=15.5,ymax=25.8,ytick={16,18,20,22,24},
      xlabel={query drive, 64 revisits each},ylabel={revisit PSNR (dB)}]
    \draw[draw=g4,line width=.6pt] (axis cs:1,17.19) -- (axis cs:1,17.39);
    \draw[draw=g4,line width=.6pt] (axis cs:2,16.55) -- (axis cs:2,16.83);
    \draw[draw=g4,line width=.6pt] (axis cs:3,20.96) -- (axis cs:3,21.06);
    \draw[draw=g4,line width=.6pt] (axis cs:4,22.58) -- (axis cs:4,22.90);
    \draw[draw=g4,line width=.6pt] (axis cs:5,20.34) -- (axis cs:5,20.63);
    \draw[draw=g4,line width=.6pt] (axis cs:6,16.84) -- (axis cs:6,16.95);
    \addplot[only marks,mark=square,mark size=1.8pt,draw=ink,line width=.6pt] coordinates {(1,17.19) (2,16.55) (3,20.96) (4,22.81) (5,20.34) (6,16.95)};
    \addplot[only marks,mark=diamond*,mark size=2pt,draw=white,fill=tea,line width=.4pt] coordinates {(1,17.39) (2,16.83) (3,21.06) (4,22.58) (5,20.63) (6,16.84)};
    \addplot[only marks,mark=*,mark size=1.9pt,draw=white,fill=acc,line width=.4pt] coordinates {(1,17.37) (2,16.81) (3,21.04) (4,22.90) (5,20.59) (6,16.84)};
    \node[sub,anchor=north west,text=acc,align=left] at (axis cs:.55,25.65) {within 0.3 dB of relevant-only;\\ all opened entries from the query drive};
  \end{axis}
  \begin{scope}[shift={(.0,-.58)}]
    \path[keyframe] (-0.12,-0.44) rectangle (16.72,0.30);
    \draw[ours] plot[mark indices={2}] coordinates {(0.00,0.08) (0.21,0.08) (0.42,0.08)}; \node[key] at (0.50,0.08) {A: SLA read};
    \draw[inkd] plot[mark=none] coordinates {(2.74,0.08) (2.95,0.08) (3.16,0.08)}; \node[key] at (3.24,0.08) {A: whole-drive dense read};
    \draw[only marks,mark=square,mark size=1.8pt,draw=ink,line width=.6pt] plot[mark indices={1}] coordinates {(8.51,0.08) (8.51,0.08)}; \node[key] at (8.80,0.08) {B: relevant chunks only};
    \draw[only marks,mark=diamond*,mark size=2pt,draw=white,fill=tea,line width=.4pt] plot[mark indices={1}] coordinates {(11.79,0.08) (11.79,0.08)}; \node[key] at (12.08,0.08) {own drive};
    \draw[only marks,mark=*,mark size=1.9pt,draw=white,fill=acc,line width=.4pt] plot[mark indices={1}] coordinates {(13.57,0.08) (13.57,0.08)}; \node[key] at (13.86,0.08) {all nine drives};
    \node[key,text=g2] at (0.00,-0.22) {A: drives 0002 + 0009, 64 queries each. B: 64 revisits per query drive, stored frames within 518 frames of the query excluded.};
  \end{scope}
\end{tikzpicture}}
\caption{Additional KITTI-360 retrieval results.
\textbf{(A)} Whole-drive read-budget sweep on drives 0002 and 0009,
64 queries each; dashed line: the whole-drive dense read.
\textbf{(B)} Relevant-only, own-drive, and nine-drive archives on six
query drives, 64 revisits each, excluding stored frames within 518 frames of the query.
The fused archive spans 1.87--1.98 hours, summed over independent drives.
Both evaluations use the final RGB codec.}
\label{fig:kitti-retrieval}
\end{figure}

\begin{figure}[!ht]
\centering
\resizebox{0.88\linewidth}{!}{\input{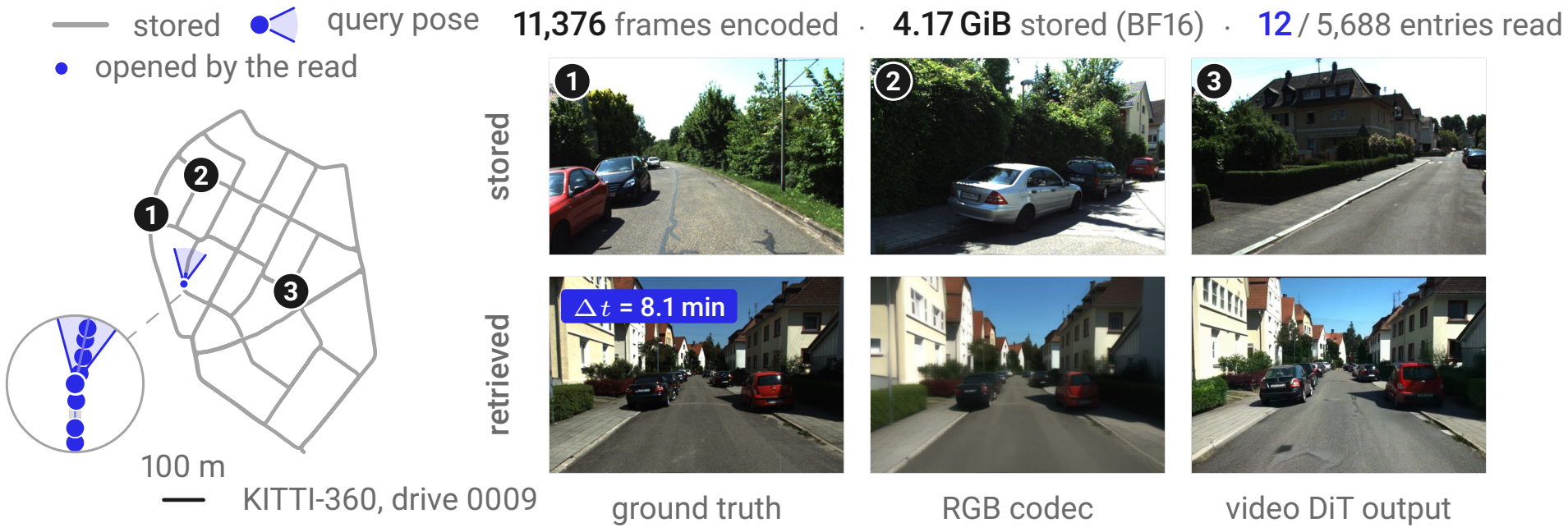}}
\caption{Retrieval across an 8.1-minute revisit on KITTI-360 drive 0009,
using 12 of 5,688 entries to recover the earlier street view. Left: the stored
trajectory, the query pose and the entries opened by the read. Right: stored
views, the ground truth, the RGB codec reconstruction and video DiT output.}
\label{fig:kitti-example}
\end{figure}

Figure~\ref{fig:kitti-retrieval} complements
Section~\ref{sec:exp:hourscale}. On whole-drive archives, reading $K=8$
entries reaches 17.39\,dB versus 14.58\,dB for the dense read.
Across six query drives and 384 revisits, adding the other eight
drives keeps quality within 0.3\,dB of relevant-only reads. All opened
entries come from the query drive, and 92--100\% come from relevant chunks.
Figure~\ref{fig:kitti-example} shows retrieval across an 8.1-minute gap.

\FloatBarrier

\FloatBarrier
\section{Full Qualitative Comparison}
\label{app:qualitative-comparison}

\begin{figure}[!ht]
\centering
\resizebox{\linewidth}{!}{\input{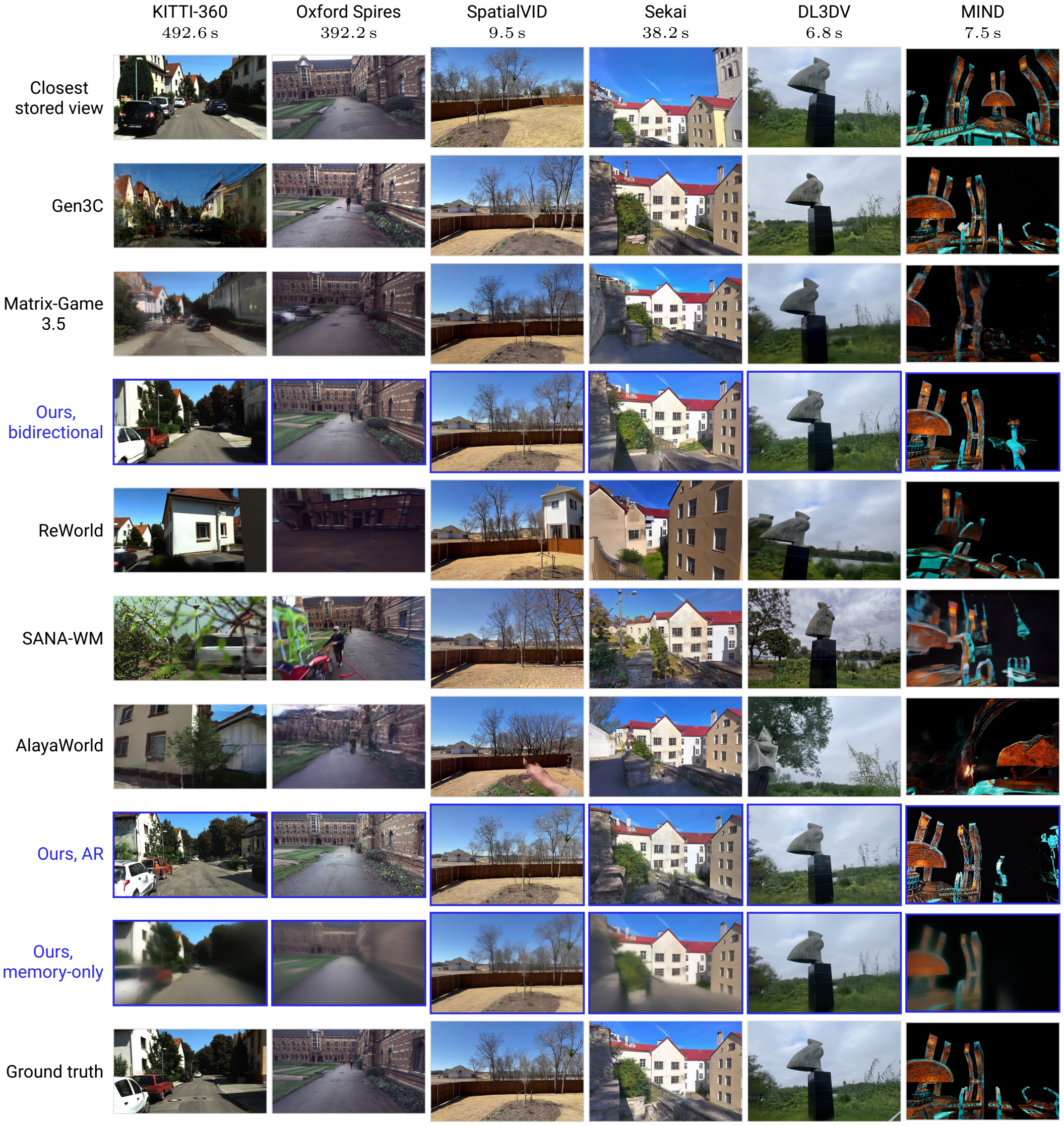}}
\caption{Full qualitative comparison.
Each column shares one target across all methods; method rows follow
Table~\ref{tab:benchmarks}, with the closest stored view and ground truth for reference.
Labels give the capture-time gap between the closest stored view and the target,
not time since the last observation. All images use the shared evaluation
crop for that clip, with aspect ratios
preserved. Memory-only uses the separately trained RGB codec.}
\label{fig:exp-generation-full}
\end{figure}

Figure~\ref{fig:exp-generation-full} complements
Figure~\ref{fig:exp-generation} with all eight methods on six examples from the evaluation set in Table~\ref{tab:benchmarks}. All six clips differ from those
in Figure~\ref{fig:exp-generation}.

% !TEX root = ../iclr2027_conference.tex
\FloatBarrier
\section{Static-Object Persistence: Successes and Limitations}
\label{app:persistbench-static}

\begin{figure}[!ht]
\centering
\resizebox{\linewidth}{!}{\input{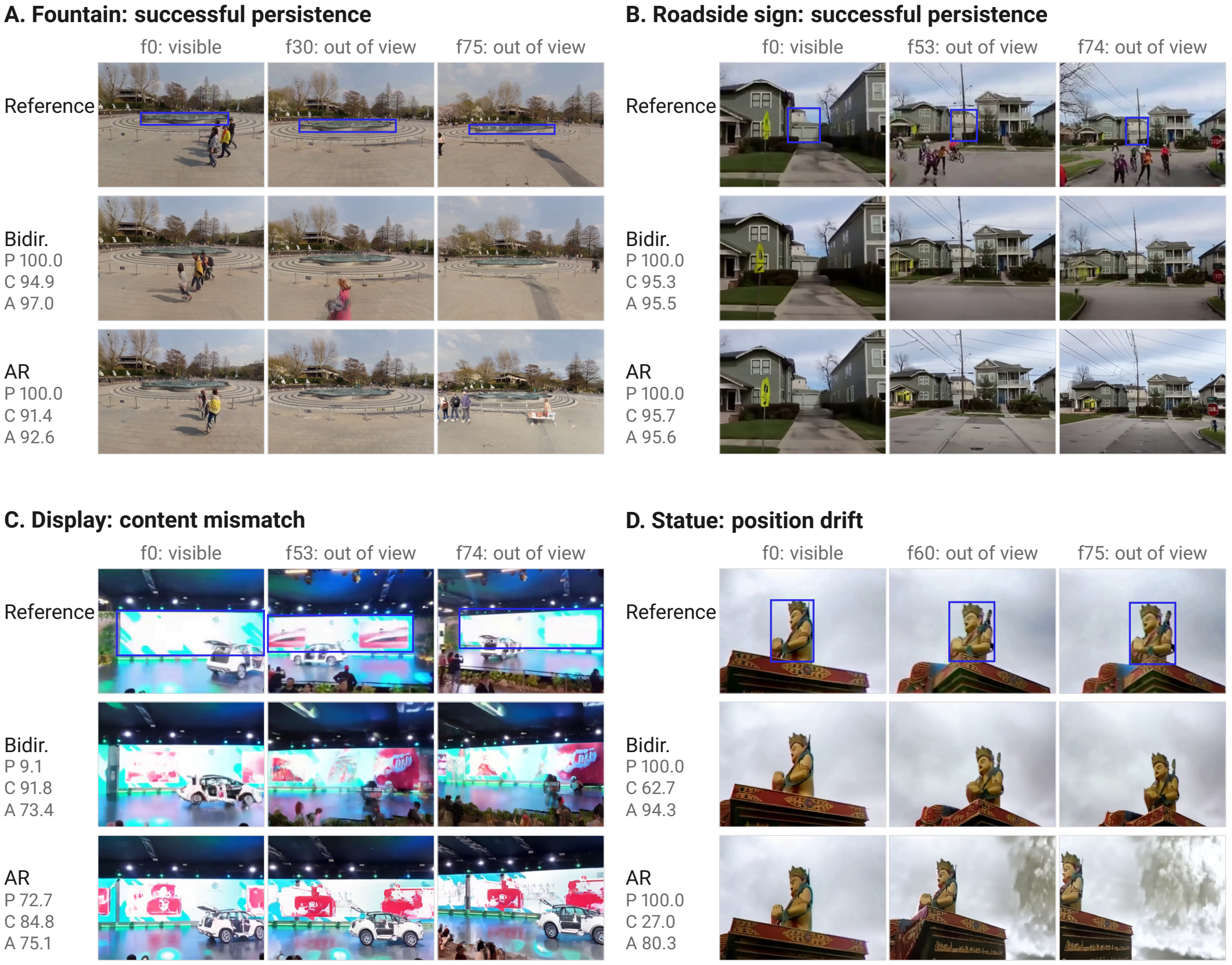}}
\caption{Successful and weaker static-target examples.
Rows show reference, bidirectional (Bidir.) and AR; columns show the initial frame,
the first frame with the target outside the input view, and the last such
frame. Blue boxes identify the reference target. P/C/A denote invisible-interval
permanence, continuity and appearance scores (0--100; higher is better).
A--B preserve the evaluated static target.
C retains the display's location but changes its content. D retains the statue
but misplaces it, especially in AR. Frames are shown at the shared evaluation
field of view.}
\label{fig:persistbench-static}
\end{figure}

Figure~\ref{fig:persistbench-static} shows four static-target cases
from our PersistBench~\citep{persistbench} evaluation. The fountain
and roadside sign remain recognizable after leaving the input view.
The display illustrates content mismatch despite a stable physical surface;
the statue illustrates positional drift despite retained identity.
Both models generate at $768\times512$ using metric camera
estimates and conditioning on the source clip only, with no reference RGB anchor.
Their native window has
129 RGB frames; padded frames are not scored.

These four source-distinct cases were selected from 947 static cases completed by both models using frozen scores before visual inspection:
two with P$\geq95$, C$\geq85$ and A$\geq85$ for both models;
one with bidirectional P$\leq25$; and one with bidirectional P$\geq90$ but
C$\leq65$ or A$\leq75$. Deterministic selection also required the median
reference target to occupy 2--50\% of the image for legibility.

\end{document}